\documentclass[10pt,twocolumn,letterpaper]{article}

\usepackage[pagenumbers]{cvpr}      %

\usepackage{cuted}    %
\usepackage{caption}  %
\usepackage{wrapfig}
\usepackage{listings}
\usepackage{xcolor}

\definecolor{cvprblue}{rgb}{0.21,0.49,0.74}
\usepackage[breaklinks,colorlinks,allcolors=cvprblue]{hyperref}

\usepackage{xcolor,enumitem,amsmath,amssymb}

\title{HALO: Holistic Amodal Layered Vectorization for Editable SVGs}

\usepackage{color}
\usepackage{xcolor}
\usepackage{graphicx}
\usepackage{booktabs}
\usepackage{amsmath, amsthm, amsfonts, amssymb}
\usepackage{mathrsfs}
\usepackage{textcomp}
\usepackage{epstopdf}
\usepackage{multirow}
\usepackage{wrapfig}
\usepackage{booktabs} %
\usepackage[ruled]{algorithm2e} %
\usepackage{algorithmicx}  
\usepackage{algpseudocode}
\usepackage{ragged2e}
\usepackage[normalem]{ulem}
\usepackage{bm}
\usepackage{makecell}

\SetAlFnt{\small}
\SetAlCapFnt{\small}
\SetAlCapNameFnt{\small}
\SetAlCapHSkip{0pt}

\definecolor{green}{rgb}{0, 0.5, 0}
\definecolor{orange}{rgb}{0.6, 0.3, 0.1}
\definecolor{red}{rgb}{1.0, 0.0, 0.0}
\definecolor{teal}{rgb}{0.0, 0.4, 0.4}
\definecolor{purple}{rgb}{0.65,0,0.65}
\definecolor{saffron}{rgb}{0.95,0.75,0.2}
\definecolor{turquoise}{rgb}{0.0,0.5,0.5}
\definecolor{brown}{rgb}{0.5, 0.16, 0.16}
\definecolor{brickred}{rgb}{.6, .2 .1}
\definecolor{coral}{rgb}{1,0.45,0.33}
\definecolor{newcolor}{rgb}{.8,.349,.1}
\definecolor{ceruleanblue}{rgb}{0.16, 0.32, 0.75}

\author{%
Jianhuang He$^{1}$ \quad Min Lu$^{2}$ \quad Yuanfeng He$^{1}$ \quad Zheng Gu$^{1}$\\
Zhida Sun$^{1}$ \quad Daniel Cohen-Or$^{3}$ \quad Hui Huang$^{1,*}$\\[4pt]
{\normalsize $^{1}$Shenzhen University}\\
{\normalsize $^{2}$The Hong Kong University of Science and Technology (Guangzhou)}\\
{\normalsize $^{3}$School of Computer Science, Tel Aviv University}\\[2pt]
{\small $^{*}$Corresponding author: \href{mailto:hhzhiyan@gmail.com}{\nolinkurl{hhzhiyan@gmail.com}}}
}
\hypersetup{pdftitle={HALO: Holistic Amodal Layered Vectorization for Editable SVGs},pdfauthor={Jianhuang He, Min Lu, Yuanfeng He, Zheng Gu, Zhida Sun, Daniel Cohen-Or, Hui Huang}}

\begin{document}

\maketitle

\begin{strip}
\vspace{-3em} %
\centering
\includegraphics[width=\linewidth]{figures/teaser_new3.pdf}
\captionsetup{hypcap=false}
\captionof{figure}{\textbf{Amodal layered vectorization}. Given a flat style image (left), our method recovers a semantic object as a complete shape, including the parts hidden by other objects, and stacks the objects in a valid drawing order (middle). The resulting SVG can be freely edited into new scenes (two examples here): moving or rearranging objects reveals coherent content underneath rather than holes (right).} 
\captionsetup{hypcap=true}
\label{fig:teaser}%
\end{strip}

\begin{abstract}
Image vectorization converts raster images into scalable vector graphics, yet reproducing an image's appearance by itself does not ensure meaningful editing. Most methods vectorize only visible regions, leaving objects fragmented by occlusion: moving or deleting one exposes holes and broken shapes. Recent layer-peeling approaches recover hidden content by progressively removing foreground layers. We instead take a holistic view and introduce \emph{holistic amodal layered vectorization}, which reconstructs the entire scene as a coherent set of complete, semantic objects with consistent stacking, and present \textit{HALO}, a framework that realizes it. 
HALO decomposes the image into semantic objects and their internal parts, and organizes them in a scene-level occlusion graph inferred from depth and semantic cues. Guided by this graph, we cast amodal completion as in-context visual prompting: each object is completed independently by a generative model conditioned on the scene, its direct occluders, and its visible extent, so that the reconstruction of one object does not depend on that of others. The completed objects are then assembled in a globally consistent drawing order and converted into compact vector paths. Our experiments show that HALO outperforms state-of-the-art layered vectorization methods in amodal completion accuracy, and layer-ordering correctness, with the largest gains on scenes with many overlapping objects, and enables objects to be freely removed.

\end{abstract}
\section{Introduction}
\label{sec:intro}

Vector graphics provide a natural representation for visual editing,
allowing shapes to be scaled and edited~\cite{ma2022towards}. 
Beyond reproducing the appearance of an illustration, a useful vector
representation should organize its content into simple semantic
objects that can be independently edited, moved, or rearranged.
This requires recovering plausible complete shapes of objects, including their hidden
portions, and arranging them in a consistent drawing order.
As illustrated in Fig.~\ref{fig:teaser}, such a representation makes
scene editing straightforward: moving or removing an object reveals
coherent content underneath, without exposing holes or broken shapes.

Recovering this structure requires reasoning about both object
geometry and spatial relationships. Occlusion hides parts of objects,
while uncertain ordering makes it difficult to determine
which regions must be completed. These challenges become much more
pronounced in scenes with many overlapping objects, where an object's
visible parts may be fragmented by several occluders. Prior work has considered both shape completion and layer ordering (e.g.~\cite{law2025depth,maruani2026illustrators}).
Among them, sequential layer-peeling approaches address this problem by repeatedly
removing foreground layers and reconstructing the content underneath~\cite{wu2025layerpeeler,hu2026amodalsvg}.
However, each step depends on earlier decisions, so errors in
ordering or completion can propagate through the reconstruction.
This motivates an approach that establishes the scene's occlusion
structure before reconstructing its hidden content.

We introduce HALO, a framework built around
holistic amodal layered vectorization.
Our central idea is to reconstruct an image as a coherent collection
of complete semantic objects by reasoning about the entire scene
and its occlusion relationships.
This holistic view provides each object's reconstruction with
scene-level context, while allowing objects to be completed
independently of one another.
The resulting layered representation combines complete object geometry,
semantic organization, and consistent drawing order within an
editable SVG.

HALO first decomposes the image into semantic objects and their
internal parts. It then constructs a scene-level occlusion graph
by combining semantic reasoning with geometric evidence.
Rather than directly accepting the relationships proposed by a
vision-language model, HALO cross-checks them against depth cues, helping disambiguate
object ordering.
Guided by this graph, a generative model 
estimates each object's complete shape
through in-context visual prompting, conditioned on the scene, its direct
occluders, and its visible regions.
The completed objects are assembled in a consistent drawing order
and converted into compact vector paths, with internal parts
organized under their semantic objects.

To evaluate this setting, we construct a benchmark of 100 testing samples
with ground-truth complete object layers and drawing order,
spanning object-centric images through challenging scenes with
substantial overlap.
Our experiments demonstrate that HALO achieves superior semantic organization, amodal completeness, layer ordering, and editability, while maintaining competitive visual fidelity.
Through a variety of editing examples, we further demonstrate object-level editing, including moving, removing, and rearranging objects. 
\section{Related work}
\label{sec:formatting}

\paragraph{Image Vectorization.}
Image vectorization represents raster images with scalable geometric primitives. 
Classical methods employ diffusion curves for smooth color transitions~\cite{orzan2008diffusion} or fit piecewise-smooth boundaries to image regions~\cite{dominici2020polyfit}. Differentiable rasterization~\cite{li2020diffvg} and efficient B\'{e}zier splatting~\cite{liu2025beziersplatting} enable direct optimization of vector parameters against raster observations. LIVE~\cite{ma2022towards} progressively introduces and optimizes layered B\'{e}zier paths, while Optimize \& Reduce~\cite{hirschorn2024optimize} removes low-contribution primitives to obtain compact reconstructions. AdaVec~\cite{zhao2025adavec} further adapts path and control-point allocations to image complexity, while AnchorFlow~\cite{jiang2026anchorflow} predicts sparse anchor placements for editable curves. Segmentation-guided approaches, such as SAMVG~\cite{zhu2024samvg} and SGLIVE~\cite{zhou2024sglive}, provide geometric priors for path construction.

Learning-based approaches infer vector primitives or drawing programs from images. Im2Vec~\cite{reddy2021im2vec} and ClipGen~\cite{shen2021clipgen} learn raster-conditioned vector representations; SuperSVG~\cite{hu2024supersvg} predicts and refines paths from superpixel regions. StarVector~\cite{rodriguez2025starvector} generates SVG code directly, whereas VectorArk~\cite{gehlaut2026vectorark} uses rounded polygons for robust geometric prediction. Beyond raster fidelity, semantic structure and editability motivate progressive semantic simplification in LIVSS~\cite{wang2025semantic}, hierarchical proxy geometry~\cite{chen2025easyeditable}, designer-inspired drawing sequences in LayerTracer~\cite{song2025layertracer}, and semantic/depth-aware refinement in SuperSVG++~\cite{hu2026supersvg++}.

Recent methods address layer ordering and occluded geometry.
Image Vectorization with Depth~\cite{law2025depth} combines
shape ordering with curvature-based completion, while
Illustrator's Depth~\cite{maruani2026illustrators} predicts
drawing-layer indices.
LayerPeeler~\cite{wu2025layerpeeler} and
AmodalSVG~\cite{hu2026amodalsvg} recover complete layers
through semantic peeling and amodal reconstruction.
SemLayer~\cite{xu2026semlayer} restores occluded components,
while compositional SVG generation~\cite{park2026compositional}
combines hierarchical parsing with amodal recovery.
In contrast, HALO infers scene-level semantic occlusion
structure and reconstructs complete objects with internal
details before vector fitting, decoupling semantic ownership
from global drawing order.

\begin{figure*}[!ht]
    \centering
    \includegraphics[width=\linewidth]{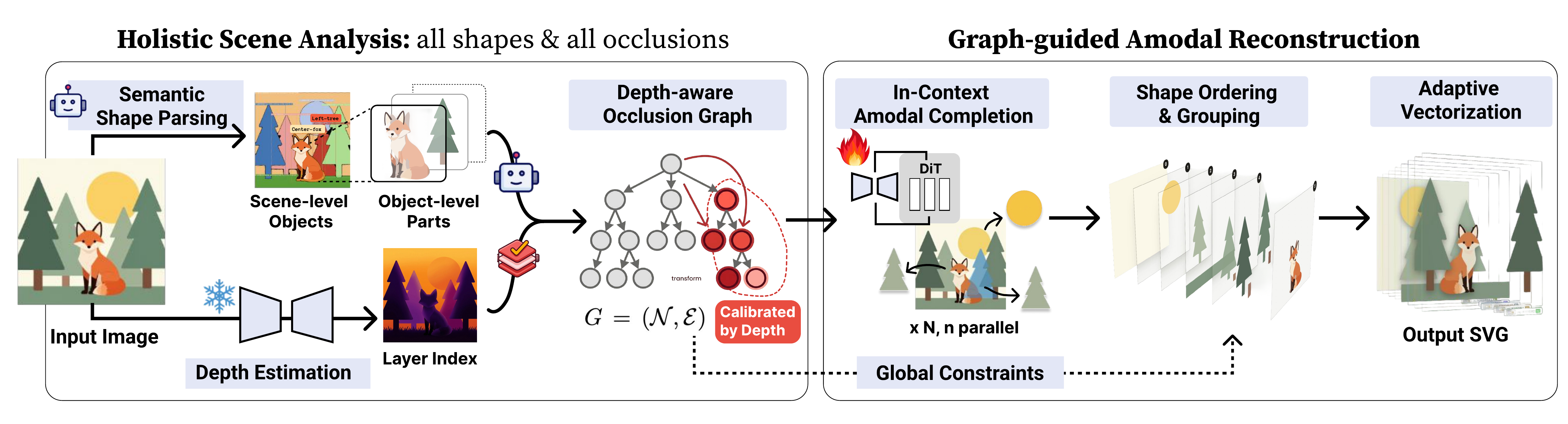}
    \caption{
       \textbf{Overview.} 
        HALO first analyzes the whole scene:
        it parses the image into semantic shapes and connects them by a
        depth-aware occlusion graph. Guided by this graph, every
        occluded shape is completed independently, and all shapes are
        then ordered, grouped, and vectorized into an amodal layered
        SVG.}
    \label{fig:pipeline}
\end{figure*}

\paragraph{Layer Decomposition.} Early decomposition methods extract editable color or opacity components via RGB-space geometry~\cite{tan2016rgb}, soft color unmixing~\cite{aksoy2017soft}, or advanced blending models~\cite{koyama2018blend, hertz2026flowless}. LayerDiffuse~\cite{zhang2024layerdiffuse} extends image synthesis to transparent outputs, whereas LayerDecomp~\cite{yang2025layerdecomp} separates foregrounds from backgrounds while preserving effects such as shadows and reflections. LayerD~\cite{suzuki2025layerd} extracts graphic-design layers, and Qwen-Image-Layered~\cite{yin2026qwenlayered} decomposes images into semantically disentangled RGBA layers. DiffDecompose~\cite{wang2026diffdecompose} addresses alpha-composited layers; \citet{gu2026cycle} separate logos from supporting objects; and~\citet{chen2026inpaintdecomp} repurpose inpainting models to reconstruct editable foreground and background layers.

Beyond visible-layer separation, restoring a usable design stack requires reasoning about order and hidden shape. Image Vectorization with Depth~\cite{law2025depth} jointly estimates shape ordering and completes missing boundaries with curvature-based inpainting. Illustrator's Depth~\cite{maruani2026illustrators} predicts discrete drawing-layer indices. LayerPeeler~\cite{wu2025layerpeeler} uses a vision-language-derived layer graph to peel foreground elements and inpaint the underlying image. Related iterative removal and inpainting appear in photorealistic simplification~\cite{rosenthal2026simplification}, though this task does not itself produce vector layers.

\paragraph{Amodal Completion.}
Amodal completion aims to recover the complete extent of an object,
including regions hidden by occlusion.
C2F-Seg~\cite{gao2023coarse} incorporates a learned shape prior to
predict a coarse amodal mask and subsequently refines it using
visual features.
SDAmodal~\cite{zhan2024amodalinwild} leverages pretrained Stable
Diffusion representations for amodal segmentation across diverse
object categories.

Generative approaches use image synthesis priors to infer plausible
hidden content.
pix2gestalt~\cite{ozguroglu2024pix2gestalt} fine-tunes a conditional
diffusion model to synthesize complete objects from partial
observations, enabling downstream amodal segmentation.
Mixed Context Diffusion~\cite{xu2024mixedcontext} combines image
contexts during diffusion sampling and progressively completes
occluded objects without task-specific training.
OWAAC~\cite{ao2025openworld} integrates language-guided querying,
segmentation, occlusion analysis, and iterative inpainting to
reconstruct complete RGBA objects in open-world scenes.

More closely related to vector graphics,
SemLayer~\cite{xu2026semlayer} adapts pix2gestalt to the icon domain
to recover complete semantic components from flattened icons.
Our method instead targets scene-level flat illustrations and
explicitly incorporates direct-occluder information from an occlusion
graph. We fine-tune FLUX.1-Fill-dev using LoRA in a three-panel
inpainting formulation, where the occluder-annotated scene and the
visible target mask condition the generation of a complete mask image.

\section{What Makes an SVG Editable?}
\label{sec:formulation}

A vector image may faithfully reproduce its raster input and
still be difficult to edit. Its paths may follow visible
color boundaries rather than meaningful objects, while
occluded regions remain missing. As a result, moving or
removing an object may reveal holes, fragmented shapes, or
incorrectly ordered content. Meaningful editing requires
more than an accurate rendering: it calls for recovering
the underlying scene as a set of complete,
semantically organized objects.

Consider an image $I$ over the pixel domain $\Omega$,
depicting $N$ semantic objects
$\mathcal{O} = \{o_i\}_{i=1}^{N}$, such as a cat, a book,
or the sky. Each object $o_i$ has a visible region
$V_i \subseteq \Omega$ and a complete, or \emph{amodal},
region $A_i \supseteq V_i$, which includes its hidden
portions~\cite{kanizsa1979organization}. Objects may
also contain semantic parts, such as the ears and eyes
of a deer, which are represented hierarchically
(Fig.~\ref{fig:shapes}). An SVG $S$ consists of vector
paths drawn in a particular order. We denote by
$S_i \subseteq S$ the paths associated with object $o_i$.

For such a representation to support meaningful editing,
we identify four essential properties:

\begin{enumerate}[label=\textbf{C\arabic*},leftmargin=*,itemsep=2pt]
    \item \textbf{Visual fidelity.}
    The rendered SVG should faithfully reproduce the
    input image, $R(S) \approx I$.

    \item \textbf{Semantic organization.}
    Paths should represent meaningful objects, their
    parts, and visual details, rather than arbitrary
    image fragments. Each object and its paths should form a coherent, independently
    editable group.

    \item \textbf{Amodal completeness.}
    Each object should be reconstructed in its
    entirety, including regions hidden by other
    objects. Ideally, the region covered by each object's paths,
$\Omega(S_i)$, should match its complete region $A_i$.

    \item \textbf{Consistent layer ordering.}
    Objects should be arranged in a drawing order
    $\pi$ that reproduces their visible occlusion
    relationships:
    $V_i = A_i \setminus
    \bigcup_{j:\,\pi(j)>\pi(i)} A_j$.    
\end{enumerate}

These properties are closely related but not
interchangeable. A visually accurate SVG may lack
semantic structure; complete objects may still be
incorrectly ordered; and correct ordering cannot
compensate for missing hidden geometry. Together,
they define an editable representation in which
objects can be moved, removed, or rearranged while
preserving the coherence of the scene.

Recovering such a representation requires reasoning
beyond individual visible regions. In particular,
the completion of an occluded object depends on
understanding which other objects hide it and how
they are arranged in the scene. This motivates
HALO's holistic approach: rather than progressively
revealing the scene through layer peeling, we first
establish its semantic and occlusion structure,
then recover the complete objects independently,
and finally assemble them into a coherent,
editable layered SVG.

\paragraph{ Overview of our method.}
\label{sec:overview}

HALO separates \emph{scene understanding} from \emph{amodal reconstruction} (Fig.~\ref{fig:pipeline}). In contrast to peeling-based methods, it establishes a scene-wide occlusion structure once and uses this shared context to reconstruct occluded shapes independently, without conditioning each reconstruction on previously generated content.

The first stage, \textbf{Holistic Scene Analysis} (Sec.~\ref{sec:part1}), parses semantic shapes and their occlusion relationships. We represent these relationships by a directed graph $G=(\mathcal{N},\mathcal{E})$, whose nodes are semantic shapes and whose edge $(j,i)$ indicates that shape $j$ directly occludes shape $i$. Semantic parsing provides the editable units required by C2, while depth-aware graph construction establishes the ordering evidence needed for C3 and C4.

The second stage, \textbf{Graph-Guided Amodal Reconstruction} (Sec.~\ref{sec:part2}), completes occluded shapes using graph-conditioned visual prompts (C3), determines a globally consistent drawing order and semantic grouping (C2, C4), and fits adaptive B\'ezier paths to reproduce the image while preserving the recovered structure (C1). Crucially, the graph is fixed before completion, so reconstructing one shape does not require reconstructing another first.

\section{Holistic Scene Analysis}
\label{sec:part1}

\subsection{Semantic Shape Parsing}
\label{sec:segmentation}

\begin{figure}[t]
    \centering
    \includegraphics[width=\linewidth]{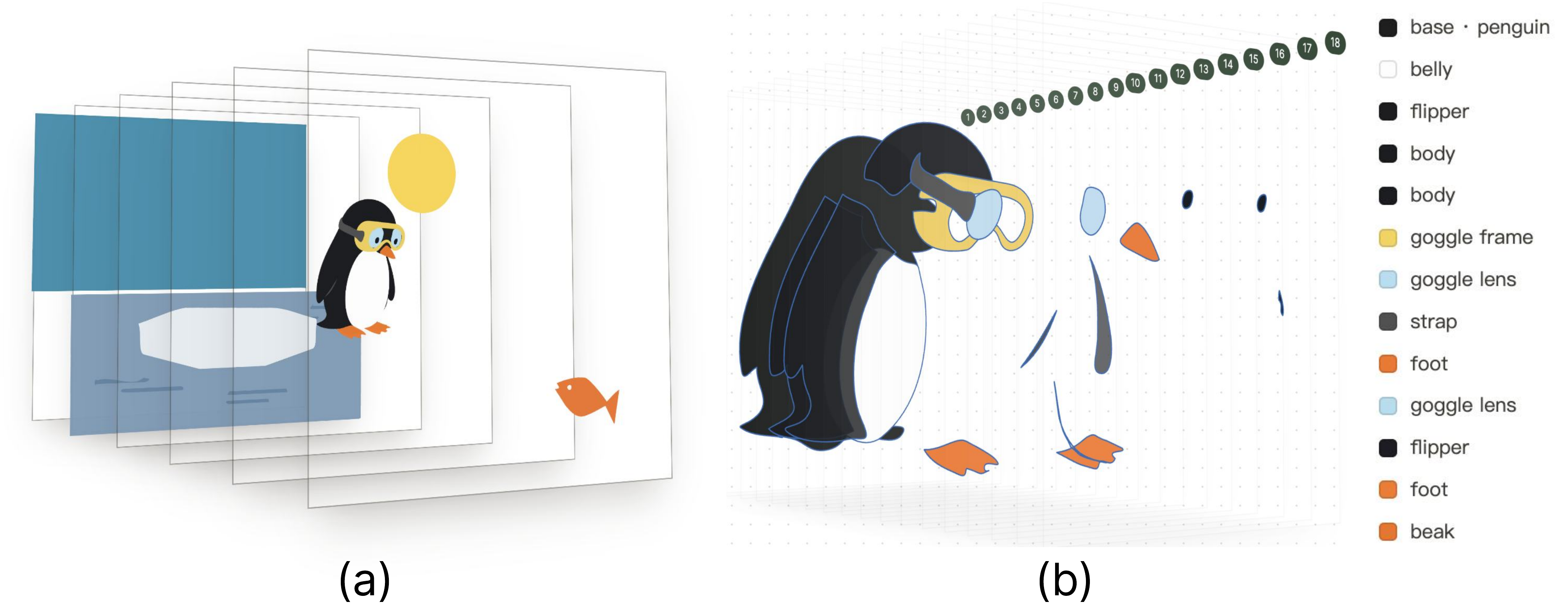}
    \caption{\textbf{Objects and semantic parts.} (a) Scene-level objects. (b) Semantic parts form editable components of an object.}
    \label{fig:shapes}
\end{figure}

We decompose the image into \emph{semantic shapes} at two levels: scene-level objects and their constituent parts (Fig.~\ref{fig:shapes}). At both levels, a VLM~\cite{qwen38} identifies semantic labels and bounding boxes, which a promptable segmentation model~\cite{carion2026sam} converts into visible masks.

At the \emph{scene level}, each detected object $o_i$ is assigned a label $s_i$ and visible mask $V_i$. At the \emph{object level}, we inspect an object crop to identify its semantic parts, such as the eyes and feet of a penguin. Each part is segmented within its parent object and retains its semantic association. Objects and parts are semantic nodes of the occlusion graph $G$ and can receive amodal masks.

Fine-scale regions, such as texture patches not captured as semantic parts, are represented as unlabeled \emph{detail shapes}. Unlike semantic shapes, these are extracted during vectorization (Sec.~\ref{sec:part2}) to improve fidelity without fragmenting object-level editability. 

\subsection{Occlusion Graph Construction}
\label{sec:graph}

We construct $G$ to encode a partial order: only shapes related
by occlusion constraints require a relative drawing order.
The final SVG uses a drawing sequence consistent with these
constraints.
We infer the occlusion edges from complementary cues:
a VLM proposes front--back relationships using learned visual
priors, while estimated depth provides an independent cue
for correcting erroneous proposals and recovering missing ones.

\paragraph{VLM Occlusion Proposal.}
We query the VLM about occlusion relationship among scene-level objects by conditioning on the input image. For object-level semantic parts, the query is restricted to the cropped parent-object context. The predicted front--back relationships form an initial edge set $\hat{\mathcal{E}}$. While VLM proposals achieve fair precision, they may miss valid occlusion relationships (Sec.~\ref{sec:ablations}).

\begin{figure}[!htb]
    \centering
    \includegraphics[width=\linewidth]{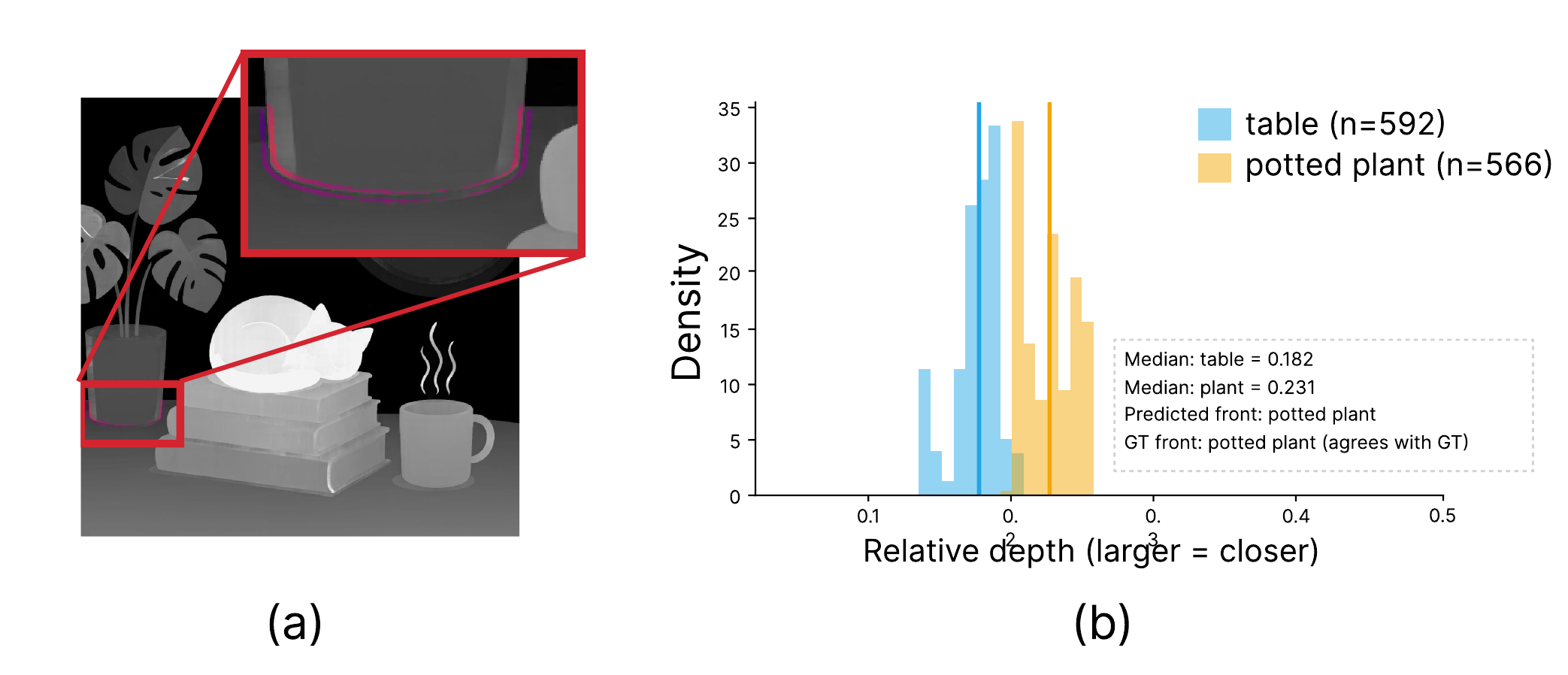}
    \caption{\textbf{Contact-band depth comparison.} (a) Estimated layer indices and contact bands near two adjacent objects. (b) Their local depth distributions: the higher median index supports placing the `potted plant' in front of the `table'.}
    \label{fig:band}
\end{figure}

\paragraph{Depth-aware Occlusion Verification.} To correct erroneous VLM predictions and recover missing relations, we obtain a per-pixel layer-index map $D$ from Illustrator's Depth~\cite{maruani2026illustrators}, with larger indices indicating regions closer to the viewer. %
Rather than comparing depth over entire shapes, we examine narrow \emph{contact bands} near their visible boundaries. This local comparison reduces interference from depth variation elsewhere in the shapes (Fig.~\ref{fig:band}).

Let $B_i^{ij}$ be the pixels of $V_i$ within distance $r$ of $V_j$, and define $B_j^{ij}$ symmetrically. We estimate the relative depth by
\begin{equation}
    z_{ij}=\operatorname{med}_{p\in B_j^{ij}}D(p)
           -\operatorname{med}_{p\in B_i^{ij}}D(p),
    \label{eq:depth_test}
\end{equation}
where $z_{ij}>0$ supports placing shape $j$ in front of shape $i$. When the depth difference exceeds a threshold, it overrides conflicting VLM proposals or resolves undecided pairs; otherwise, we retain the VLM prediction. We reject edges that form cycles, producing an acyclic occlusion graph. 

\section{Graph-Guided Amodal Reconstruction}
\label{sec:part2}

\subsection{In-Context Amodal Completion}
\label{sec:completion}

Guided by $G$, we reconstruct occluded semantic shapes independently, rather than exposing them through sequential foreground removal. The graph identifies the occluders responsible for each shape's missing regions, providing targeted cues for inferring its hidden geometry.

\begin{figure}[!htb]
    \centering
    \includegraphics[width=0.95\linewidth]{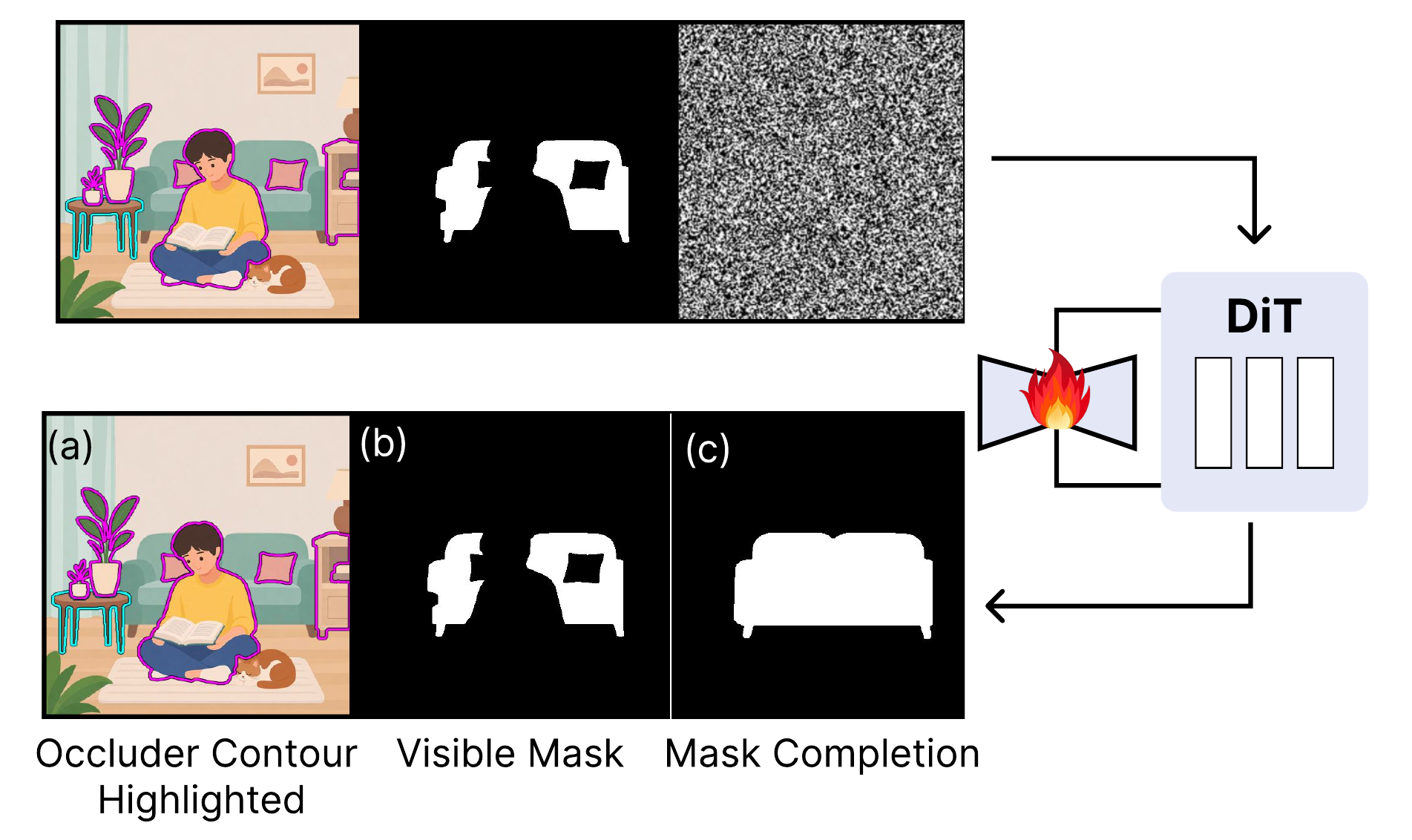}
    \caption{\textbf{Occlusion-guided in-context amodal completion.} The canvas combines (a) the source image with highlighted contours
of the target's direct occluders, (b) the visible target mask, and
(c) a blank panel where the model predicts the complete amodal mask.}
    \label{fig:13canvas}
\end{figure}

\paragraph{Occlusion-guided Inpainting.}
We formulate amodal completion as a visual in-context prediction task. For each target shape $i$, we assemble a $1\times3$ canvas with (a) the source image annotated with its direct occluders, (b) the target's visible mask $V_i$, and (c) a blank output panel (Fig.~\ref{fig:13canvas}). In panel (a), we highlight the contours of the target's direct occluders using colors chosen to contrast with the colors near
their boundaries, preserving the original scene context.

We fine-tune the image inpainting model FLUX.1-Fill-dev~\cite{flux2024} using low-rank adaptation (LoRA)~\cite{hu2021lora} to predict the complete amodal mask in the blank panel. The completed mask provides support for subsequent vectorization, while the observed image guides appearance fitting.

\paragraph{Training Data Construction.}
To address the scarcity of amodal annotations, we construct
training data in two stages.
First, we synthesize occlusions by recomposing shapes
from 250 SVG assets in LayerPeeler~\cite{wu2025layerpeeler},
obtaining 100 object-level and 200 part-level samples
with paired visible and amodal masks.
We fine-tune an initial completion model on these 300
samples and use it to predict amodal masks for scene
illustrations. After manual inspection and correction,
we obtain 500 additional scene-level samples.
Together, these yield 800 training samples.

\paragraph{Independent Mask Completion.}

Each object's completion depends only on the input image, its visible mask, and the fixed occlusion graph $G$, enabling parallel reconstruction without sequential error propagation.
For occluded semantic parts, we apply the same strategy within each object, using the parent-object crop and the occlusion relationships among its parts as context.

\paragraph{Layer Ordering.}
We determine the back-to-front drawing order of objects from the occlusion graph $G$, placing each occluder above the objects it occludes. For objects without explicit ordering constraints,
we use their areas as a heuristic criterion
to obtain a deterministic drawing order. Within each object, semantic parts are ordered using the same graph-based strategy. All parts remain grouped with their parent object, preserving object-level editability.

\subsection{Adaptive Vectorization}

\begin{figure}[!htb]
    \centering
    \includegraphics[width=.95\linewidth]{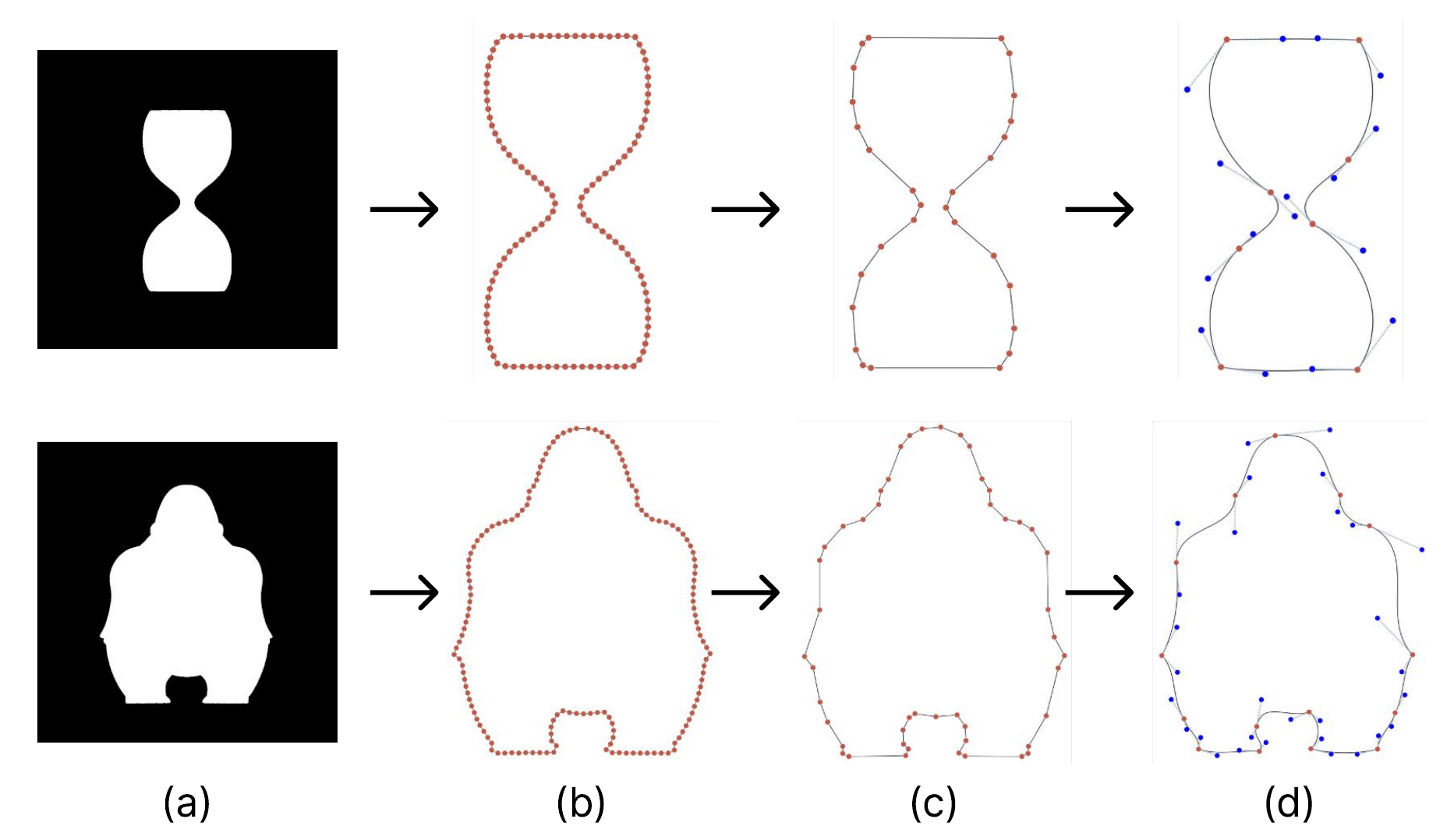}   
\caption{\textbf{Adaptive path initialization.}
(a) Recovered semantic masks.
(b) Extracted boundary samples.
(c) Greedily simplified contours with adaptively selected vertices.
(d) Cubic B\'ezier paths fitted to the simplified contours (blue dots indicate control points).}
    \label{fig:adaptive}
\end{figure}

\paragraph{Adaptive Path Initialization.}
There are two types of shapes, semantic shapes and detailed shapes. We initialize semantic shapes as cubic B\'ezier paths with complexity adapted to their contours. As shown in Figure~\ref{fig:adaptive}, given a recovered mask (a), we extract its boundary samples (b) and greedily simplify the contour by repeatedly selecting the longest span whose approximation error remains below a prescribed threshold~\cite{douglas1973algorithms}.
The resulting vertices (c) define segments to which cubic B\'ezier curves are fitted using least squares (d).
This error-bounded strategy uses fewer segments in smooth regions while retaining additional control points around sharp turns and intricate boundaries, balancing geometric fidelity and path compactness.

To capture fine-grained appearance beyond semantic shapes, we further initialize \textit{detail paths} from the residual between the input image and the rendered semantic shapes, followed by differentiable refinement using DiffVG~\cite{li2020diffvg}.

\paragraph{Structure-preserving Optimization.}
We refine the initialized B\'ezier paths through differentiable rasterization~\cite{li2020diffvg}, jointly optimizing their geometry and colors while preserving semantic structure using the following objective:
\begin{equation}
    \mathcal{L}
    = \lambda_{\mathrm{mse}}\mathcal{L}_{\mathrm{mse}}
    + \lambda_{\mathrm{tan}}\mathcal{L}_{\mathrm{tan}}
    + \lambda_{\mathrm{sem}}\mathcal{L}_{\mathrm{sem}},
    \label{eq:loss}
\end{equation}
where
\begin{equation}
\begin{aligned}
\mathcal{L}_{\mathrm{mse}}
&= \frac{1}{|\Omega|}
   \sum_{p\in\Omega}
   \|R(S)(p)-I(p)\|_2^2,\\
\mathcal{L}_{\mathrm{tan}}
&= \frac{1}{|\mathcal{J}|}
   \sum_{j\in\mathcal{J}}
   (1-\cos\theta_j),\\
\mathcal{L}_{\mathrm{sem}}
&= \frac{1}{|\mathcal{Q}|}
   \sum_{(q,i)\in\mathcal{Q}}
   \big[\max(0,d_i(q))\big]^2.
\end{aligned}
\label{eq:loss_terms}
\end{equation}
Here, $R(S)$ is the rasterized SVG, and $\Omega$ denotes the image pixels. The reconstruction loss $\mathcal{L}_{\mathrm{mse}}$ matches the rendered image to the input (C1). The tangent loss $\mathcal{L}_{\mathrm{tan}}$ encourages smooth transitions between adjacent B\'ezier segments, where $\mathcal{J}$ contains only joins identified as smooth, leaving intentional corners unconstrained. The semantic loss $\mathcal{L}_{\mathrm{sem}}$ keeps detail paths within their parent shapes (C2): $\mathcal{Q}$ contains sampled detail-path points $q$ and their parent-shape indices $i$, while $d_i(q)$ is the signed distance to the boundary of parent mask $A_i$, positive outside and negative inside. Thus, only points outside their parent shapes incur a penalty.

\section{Evaluation}
\label{sec:experiments}

\subsection{Evaluation of Overall Vectorization Quality}

\paragraph{Baseline Methods.}
We compare HALO with conventional vectorization methods,
including LIVE~\cite{ma2022towards}, Optimize \& Reduce
(O\&R)~\cite{hirschorn2024optimize}, AdaVec~\cite{zhao2025adavec}, LIVSS~\cite{wang2025semantic}, Illustrator's Depth~\cite{maruani2026illustrators}. 
We further include two VLM methods, Qwen3.8~\cite{qwen38} and LayerPeeler~\cite{wu2025layerpeeler}. 
Other relevant methods~\cite{hu2026amodalsvg, xu2026semlayer, park2026compositional} are excluded due to the unavailability of public implementations.

General-purpose agentic systems are excluded because
their often undisclosed workflows and computational
budgets make controlled comparisons difficult.
In contrast, HALO provides an explicit, reproducible
pipeline with measurable computational costs.

We use public implementations and recommended settings
where available. LIVE, O\&R, and LIVSS use a path
budget matched to HALO's validation-set average,
while LayerPeeler, Illustrator's Depth, AdaVec, and
Qwen3.8 follow their respective stopping criteria.

\begin{table*}[t]
\centering
\footnotesize
\setlength{\tabcolsep}{3pt}
\caption{\textbf{Quantitative comparison on the shared test subset.} Semantic precision (Sem-P Dino) is reported only for methods that explicitly assign semantic labels to paths (-- otherwise). Best results are highlighted in bold.}

\label{tab:main}
\resizebox{\textwidth}{!}{%
\begin{tabular}{lccccccccc}
\toprule
& \multicolumn{2}{c}{\textbf{C1: Visual Fidelity}} & \multicolumn{2}{c}{\textbf{C2: Semantic Organization}} & \multicolumn{2}{c}{\textbf{C3: Amodal Completion}} & \multicolumn{2}{c}{\textbf{C4: Layer Ordering}} & \multicolumn{1}{c}{\textbf{Editability}} \\
\cmidrule(lr){2-3}\cmidrule(lr){4-5}\cmidrule(lr){6-7}\cmidrule(lr){8-9}\cmidrule(lr){10-10}
Method & PSNR$\uparrow$ & LPIPS$\downarrow$ & Sem-R Dino$\uparrow$ & Sem-P Dino$\uparrow$ & Amodal IoU$\uparrow$ & Hidden IoU$\uparrow$ & Order Acc.$\uparrow$ & Order F1$\uparrow$ & PERE-MSE$\downarrow$ \\
\midrule
LIVE~\cite{ma2022towards} & 25.23 & 0.1491 & 0.8403 & -- & 0.5388 & 0.1583 & 0.5948 & 0.4755 & 0.0180 \\
O\&R~\cite{hirschorn2024optimize} & 20.41 & 0.2322 & 0.8053 & -- & 0.3491 & 0.1494 & 0.3818 & 0.2177 & 0.0280 \\
LIVSS~\cite{wang2025semantic} & 29.82 & 0.0518 & 0.8975 & -- & 0.6553 & 0.2483 & 0.5640 & 0.3571 & 0.0207 \\
AdaVec~\cite{zhao2025adavec} & 28.67 & 0.0717 & 0.9054 & -- & 0.7326 & 0.2170 & 0.6325 & 0.3657 & 0.0220 \\
Illu.'s Depth~\cite{maruani2026illustrators} & \textbf{39.85} & \textbf{0.0060} & \uline{0.9345} & -- & \uline{0.7943} & \uline{0.4391} & 0.7897 & 0.5594 & \uline{0.0097} \\
LayerPeeler~\cite{wu2025layerpeeler} & 15.17 & 0.2756 & 0.8345 & -- & 0.5259 & 0.3709 & 0.4709 & 0.3098 & 0.0462 \\
Qwen3.8~\cite{qwen38} & 19.42 & 0.1550 & 0.9269 & 0.8739 & 0.5401 & 0.4200 & \uline{0.8581} & \textbf{0.7279} & 0.0188 \\
\midrule
\textbf{HALO (ours)} & \uline{33.57} & \uline{0.0401} & \textbf{0.9427} & \textbf{0.8765} & \textbf{0.8263} & \textbf{0.4829} & \textbf{0.8705} & \uline{0.7215} & \textbf{0.0074} \\
\bottomrule
\end{tabular}
}
\end{table*}

\paragraph{Benchmark Construction.}
We collect 100 flat-style scene illustrations covering
human-centered scenes, animals, and multi-object compositions.
For each image, we use GPT-6~\cite{openai2026gpt6}
to generate a layered SVG reference with semantic
object--part hierarchies, complete (amodal) shapes,
and back-to-front drawing order.
We manually inspect and refine semantic groupings and SVG structures using predefined criteria, independently of method predictions. Given the ambiguity of occluded geometry, the annotations represent plausible rather than unique amodal completions.

\paragraph{Evaluation Metrics.}
We evaluate the four requirements for editable SVGs
(Sec.~\ref{sec:formulation}) and practical editability.
\textbf{(C1) Visual Fidelity.}
We measure reconstruction quality using PSNR and
LPIPS~\cite{zhang2018unreasonable} between the rendered
SVG and the input image.
\textbf{(C2) Semantic Organization.}
Following~\cite{park2026compositional}, we evaluate
semantic recall (Sem-R Dino) and precision (Sem-P Dino)
using DINOv2 feature similarity~\cite{oquab2023dinov2}.
Sem-R measures the average maximum similarity
between each ground-truth semantic object and
the retrieved SVG groups, while Sem-P measures
the average maximum similarity between each
predicted semantic group and the ground-truth
objects. Higher values indicate better
semantic organization.
\textbf{(C3) Amodal Completeness.}
We measure amodal IoU between predicted and ground-truth
complete object masks (Amodal IoU), and hidden IoU
between predicted and ground-truth occluded regions
(Hidden IoU).
\textbf{(C4) Consistent Layer Ordering.}
We evaluate the predicted occlusion graph against the ground truth using Pairwise Ordering Accuracy (Order Accuracy) and Occlusion F1 (Order F1). Both metrics treat occlusion edges as pairwise front–back classifications, measuring the correctness of predicted occlusion relationships between objects and between parts of the same object. 
\textbf{(5) Editability.}
Following the post-edit rendering evaluation
(PERE)~\cite{park2026compositional}, we measure MSE
(PERE-MSE) between the rendered SVGs after object
removal, translation, and layer reordering and their
ground-truth edits.

\begin{figure}[!htb]
\centering
\includegraphics[width=\linewidth]{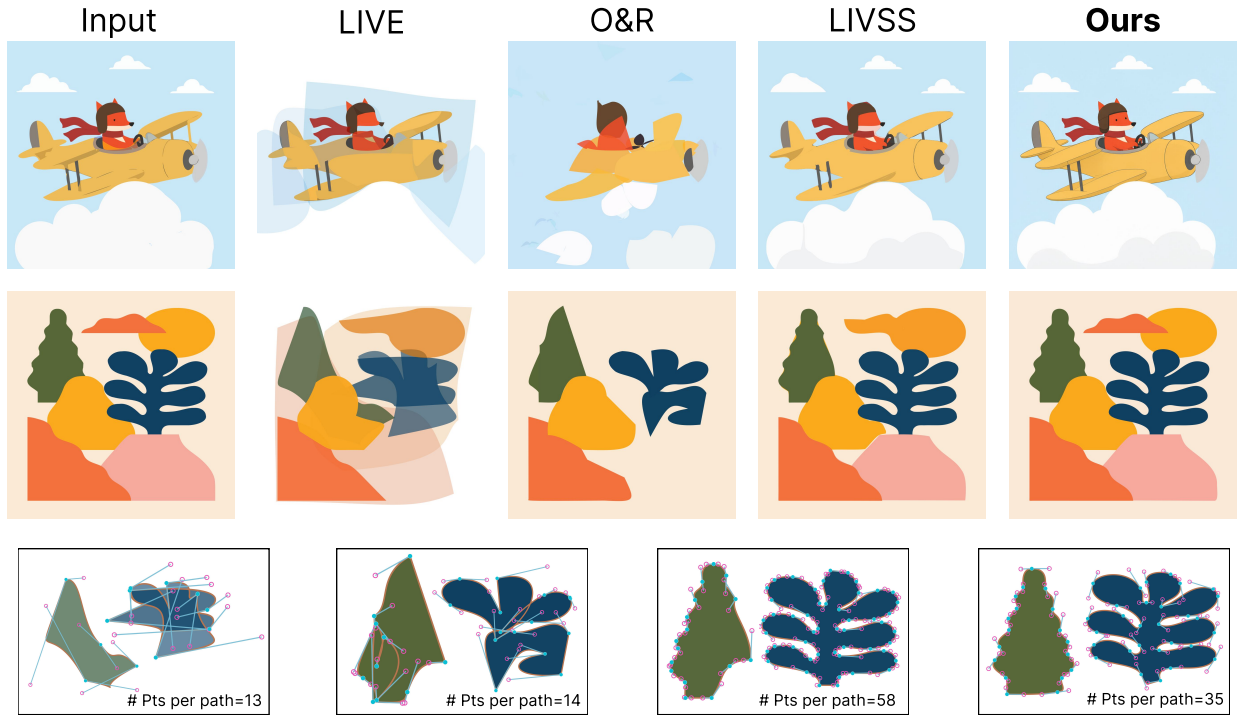}
\caption{\textbf{Qualitative comparison of visual reconstruction.}
 Comparison with optimization-based vectorization baselines under the same path budget for each example, with 42 and 8 paths, respectively. The third shows the vector path examples produced  by each method, left to right from LIVE to ours.} 
\label{fig:qualitative}
\end{figure}

\begin{figure*}[!htb]
\centering
\includegraphics[width=0.99\linewidth]{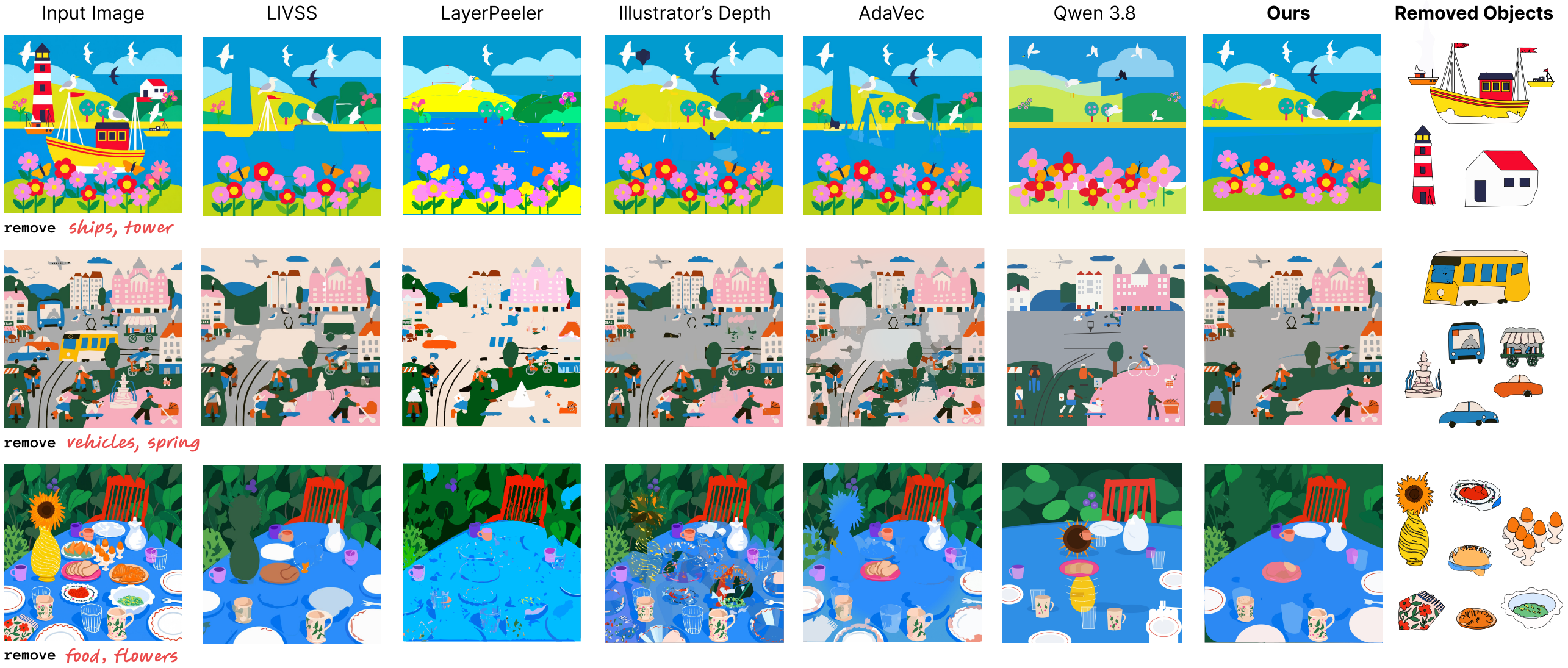}
\caption{\textbf{Qualitative comparison of object removal.}
Comparison with baseline methods on removing selected objects from layered illustrations. The objects removed by our method are shown in the rightmost column, with black outlines added to highlight their constituent SVG paths.}
\label{fig:completion}
\end{figure*}

\paragraph{Qualitative Comparison.}
Figure~\ref{fig:qualitative} compares visual reconstruction against three baselines under identical path budgets. HALO better preserves object shapes and fine details, with more coherent object geometry and compact path structure. Figure~\ref{fig:completion} compares object removal with structure-aware baselines, showing that HALO enables object-level editing without leaving holes by reconstructing complete object geometries and consistent layer ordering.

\paragraph{Quantitative Comparison.}
As shown in Table~\ref{tab:main}, HALO achieves the highest semantic recall and precision, demonstrating its ability to group paths into semantically meaningful objects. Semantic precision is reported only for methods that explicitly assign semantic labels to paths. In terms of visual fidelity, Illu.'s Depth achieves the highest PSNR and lowest LPIPS, but uses 55 paths on average, compared to HALO's 35. HALO further achieves the highest Amodal IoU and Hidden IoU, demonstrating superior shape completion under occlusion.

For layer ordering, Qwen3.8 achieves a slightly higher Order F1 (0.7279 vs. 0.7215), possibly due to its VLM-based reinterpretation and regeneration of paths, which can compromise visual fidelity (Fig.~\ref{fig:completion}). In contrast, HALO achieves the lowest PERE-MSE (0.0074), demonstrating superior editability under object removal and translation.

\subsection{Evaluation of Amodal Completion}

\paragraph{Baseline Methods.}
We evaluate HALO's amodal completion module
independently of the end-to-end vectorization pipeline.
We compare against four general amodal completion methods:
MCD~\cite{xu2024mixedcontext},
Pix2Gestalt~\cite{ozguroglu2024pix2gestalt},
SDAmodal~\cite{zhan2024amodalinwild}, and
OWAAC~\cite{ao2025openworld}.

\paragraph{Benchmark and Metrics} 

We derive object-level completion instances from
the 100 SVG scenes introduced above. We sample 500 objects with different occlusion configurations, covering three levels of direct occluders ($1$, $2$, and $\geq 3$)
and hidden-area ratios (light, medium, and heavy). After visual screening of 500 candidate configurations, we retain 213 test instances for quantitative comparison.

In addition to Amodal IoU and Hidden IoU reported
in Table~\ref{tab:main}, we evaluate hidden-boundary
accuracy using symmetric Chamfer distance
(H-BC)~\cite{barrow1977chamfer} and boundary F-score
(H-BF1@3px)~\cite{perazzi2016benchmark}, with a
3-pixel matching tolerance, computed within the
visible-occluder support region.

\begin{table}[t]
\centering
\footnotesize
\caption{\textbf{Amodal completion comparison.}
Comparison results over the 213 object-level tests. IoU is reported in percentage.}

\setlength{\tabcolsep}{4pt}
\begin{tabular}{@{}l|cccc@{}}
\toprule
Method & A-mIoU$\uparrow$ & H-mIoU$\uparrow$
& H-BC$\downarrow$ & H-BF1@3px$\uparrow$ \\
\midrule
MCD~\cite{xu2024mixedcontext}
& 76.69 & 32.39 & 23.64 & 35.04 \\
Pix2Gestalt~\cite{ozguroglu2024pix2gestalt}
& 83.07 & 57.34 & 15.44 & 56.17 \\
SDAmodal~\cite{zhan2024amodalinwild}
& \uline{88.57} & \uline{69.12} & \uline{13.54} & 51.11 \\
OWAAC~\cite{ao2025openworld}
& 78.09 & 46.24 & 20.69 & 44.62 \\
\midrule
\textbf{w/o o. highlight}
& 84.13 & 60.94 & 13.83 & \uline{56.46} \\
\textbf{Ours (full)}
& \textbf{90.34} & \textbf{73.77}
& \textbf{11.01} & \textbf{65.69} \\
\bottomrule
\end{tabular}
\label{tab:legacy-completion}
\end{table}

\paragraph{Quantitative Comparison.}
As shown in Table~\ref{tab:legacy-completion}, HALO achieves the best results across all four metrics, with an A-mIoU of 90.34\% and an H-mIoU of 73.77\%. Compared with SDAmodal, HALO also improves hidden-boundary reconstruction, reducing H-BC from 13.54 to 11.01 pixels and increasing H-BF1@3px from 51.11\% to 65.69\%. %

\subsection{Ablation Studies}
\label{sec:ablations}

\paragraph{Ablation on \textit{Occluder Highlighting} in Amodal Completion.}
We assess the contribution of explicit occluder
conditioning by removing direct-occluder highlighting (i.e., w/o o. highlight in Table~\ref{tab:legacy-completion}) while keeping the completion model and evaluation protocol unchanged. As shown in Table~\ref{tab:legacy-completion},
highlighting improves A-mIoU from 84.13\% to 90.34\%
and H-mIoU from 60.94\% to 73.77\%, while reducing
H-BC from 13.83 to 11.01 pixels and increasing
H-BF1@3px from 56.46\% to 65.69\%.
These results demonstrate that explicit occluder
context improves both hidden-region recovery
and boundary accuracy.

\paragraph{Ablation of \textit{Depth-aware} Occlusion Graph Construction.}

We evaluate the contributions of VLM reasoning and depth cues by comparing our full method with three variants: VLM-only, object-depth only, and band-depth only. As shown in Table~\ref{tab:occlusion_graph}, our full method achieves the highest recall, order accuracy, and F1. VLM-only achieves the highest precision (91.91\%), as its conservative predictions capture reliable occlusion relations but overlook ambiguous or less obvious ones, resulting in lower recall. In contrast, depth-based variants infer occlusion relations from geometric cues, offering broader coverage but risking incorrect edges from depth estimation errors. Combining VLM proposals with depth-based verification and completion, our method balances precision and recall, yielding more complete and consistent occlusion graphs.

\begin{table}[t]
\centering
\footnotesize
\caption{\textbf{Occlusion graph ablation.}
Comparison of three ablation variants: VLM-only (w/ VLM), object-based depth estimation (w/ object depth), and band-based depth estimation (w/ band depth).}
\label{tab:occlusion_graph}

\begin{tabular*}{\columnwidth}{
    @{\extracolsep{\fill}}lcccc@{}
}
\toprule
Variant
& Precision$\uparrow$
& Recall$\uparrow$
& Order Acc.$\uparrow$
& Order F1$\uparrow$ \\
\midrule
w/ VLM
& \textbf{91.91} & 66.67 & 87.82 & 77.28 \\
w/ object depth
& 89.85 & 90.14 & 95.68 & 89.99 \\
w/ band depth
& 91.04 & 88.93 & 95.79 & 89.97 \\
\midrule
\textbf{Ours (full)}
& 91.40 & \textbf{90.59}
& \textbf{96.23} & \textbf{90.99} \\
\bottomrule
\end{tabular*}
\end{table}

\section{Conclusions and Future Work}

Scene understanding is a global problem: recovering an object
requires understanding its relationships with the surrounding scene.
HALO builds on this principle by establishing a shared occlusion
structure before reconstructing complete objects independently.
This holistic approach avoids the cascading errors of sequential
reconstruction, where an incorrect decision can compromise
subsequent layers.
Our results demonstrate substantial gains over existing methods in semantic organization, amodal completeness, layer ordering, and editability, while maintaining competitive visual fidelity.
These gains are particularly pronounced in challenging scene-like
imagery, where numerous overlapping objects create a level of
complexity far beyond object-centric examples.
The resulting SVGs combine faithful reconstruction with complete,
semantically organized objects that are easy to manipulate.

While HALO substantially advances the reconstruction of
editable scenes, recovering complete semantic objects
without sacrificing fine visual details remains challenging.
Scaling to even more complex scenes raises another
interesting question: how can local analysis support
globally coherent reconstruction?
One direction is to apply HALO to overlapping image regions
and reconcile their local occlusion relationships into a
global structure.
This structure need only define a partial order:
objects require an ordering where they occlude one another,
without imposing unnecessary relationships between unrelated objects.
Another promising direction is to lift the recovered objects into 3D,
extending editing beyond image-plane manipulation to individual
object rotation and changes in camera viewpoint.
These directions build on the central lesson of our work:
a holistic understanding of the scene provides a powerful foundation
for reconstructing its parts and making the whole freely editable.

\clearpage
\section*{LLM Usage Statement}
We formulated the core ideas and research questions, set the direction of the theory, and directed the research. Alongside that, we used the coding agents Claude (Anthropic) and Codex (OpenAI) to assist with mathematical derivations, develop and verify proofs, and run numerical examples. We also used the agents to write experimental code and execute experiments in a multistep automated manner. Furthermore, we used both agents to write and polish parts of the paper, including related work, and to prepare the figures. Finally, we provided drafts of the paper to both tools and requested feedback. We reviewed and verified the AI-assisted work and take full responsibility for all content in the paper.

{
    \small
    \bibliographystyle{ieeenat_fullname}
    \bibliography{main}
}

\clearpage
\setcounter{section}{0}
\setcounter{figure}{0}
\setcounter{table}{0}
\setcounter{equation}{0}
\renewcommand{\thesection}{S\arabic{section}}
\renewcommand{\thefigure}{S\arabic{figure}}
\renewcommand{\thetable}{S\arabic{table}}
\renewcommand{\theequation}{S\arabic{equation}}
\renewcommand{\theHsection}{supp.\arabic{section}}
\renewcommand{\theHfigure}{supp.\arabic{figure}}
\renewcommand{\theHtable}{supp.\arabic{table}}
\renewcommand{\theHequation}{supp.\arabic{equation}}
\maketitlesupplementary

\section{Additional Implementation Details}

We provide complementary details on semantic parsing, occlusion reasoning, amodal completion, and vector reconstruction. We focus on design choices that are not fully illustrated in the main paper.

\subsection{Semantic Shape Parsing}
\label{sec:short_layers}

\begin{figure}[!htb]
  \centering
  \includegraphics[width=\linewidth]{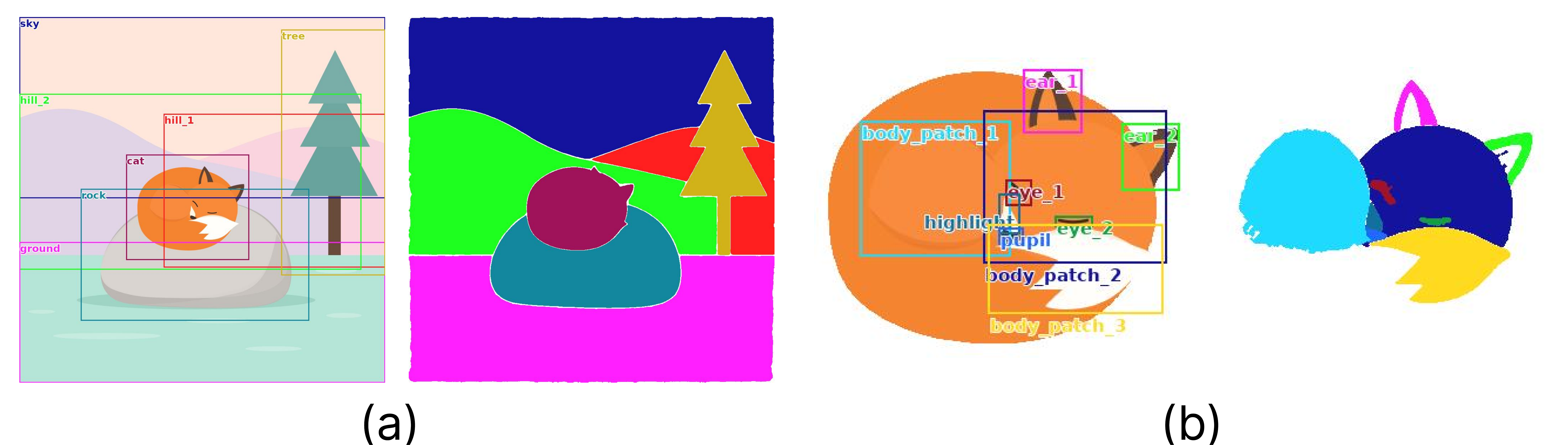}
  \caption{\textbf{Two levels of parsing.} The VLM identifies semantic labels and bounding boxes at  (a) the scene level and (b) the object level, which guide SAM-3 in extracting visible masks.}
  \label{fig:short_parse}
\end{figure}

\paragraph{Objects and Parts.} 
Given the input image, a scene-level VLM~\cite{qwen38} is queried to return the list of objects in the scene, each of which is assigned with a semantic label, a bounding box and its direct occluders. SAM~3~\cite{carion2026sam} uses the description to segment candidate masks (Fig.~\ref{fig:short_parse}(a)). The object candidate is obtained when more than $80\%$ of its mask lie inside the padded box. For each object with internal details, the parsing process is repeated in its cropped image (shown in the left of Fig.~\ref{fig:short_parse}(b)), to obtain its semantic parts. The full prompt settings is given in Section~\ref{sec:supp_prompts}.

\subsection{Occlusion Graph and Amodal Completion}
\label{sec:short_occlusion}

\paragraph{Contact-band Depth Difference Computation.}
Given two neighboring masks $V_i$ and $V_j$, we define their \textit{contact band} as a six-pixel-wide region along their contacting boundaries.
For each mask, we compute the median layer index (i.e., $\operatorname{med}_{p \in V_i} D(p)$) using only pixels within the contact band, excluding pixels shared by both masks. An occlusion relation is established if the magnitude of the normalized depth difference exceeds $0.10$, and a directed edge is added to the occlusion graph according to its sign.

\paragraph{Amodal Occlusion Inpainting.}
The $1\times3$ canvas consists of three $512\times512$ panels: the source image with direct occluders outlined, the visible target mask, and an output panel for the completed silhouette. We fine-tune FLUX.1-Fill using LoRA with a rank of 16 and perform inference with $20$ sampling steps. A predicted amodal mask is accepted only if it covers at least $80\%$ of the visible target mask.

\subsection{Vectorization and Grouping}

\paragraph{Detail Path Initialization.}
We identify candidate detail regions from the per-pixel CIELAB difference $\Delta E$ between the input and the rendering of semantic shapes filled with their median visible colors.
The difference map is Gaussian-smoothed ($\sigma=1$) and thresholded at $\Delta E \geq 18$, retaining only pixels above the threshold in the original map.
Within each object's visible region, we retain candidates at least $6$ pixels from the object boundary, with an area of at least $24$ pixels and at most $15\%$ of the object area, and an interior core of radius $2$ pixels covering at least $8\%$ of the candidate area. 
Each candidate must differ from the object's representative color by $\Delta E \geq 4$ and reduce the local MSE by at least $0.005$ when filled with its median color. All pixel thresholds are defined at a reference resolution of $512$ pixels.

\begin{figure}[!htb]
  \centering
  \includegraphics[width=\linewidth]{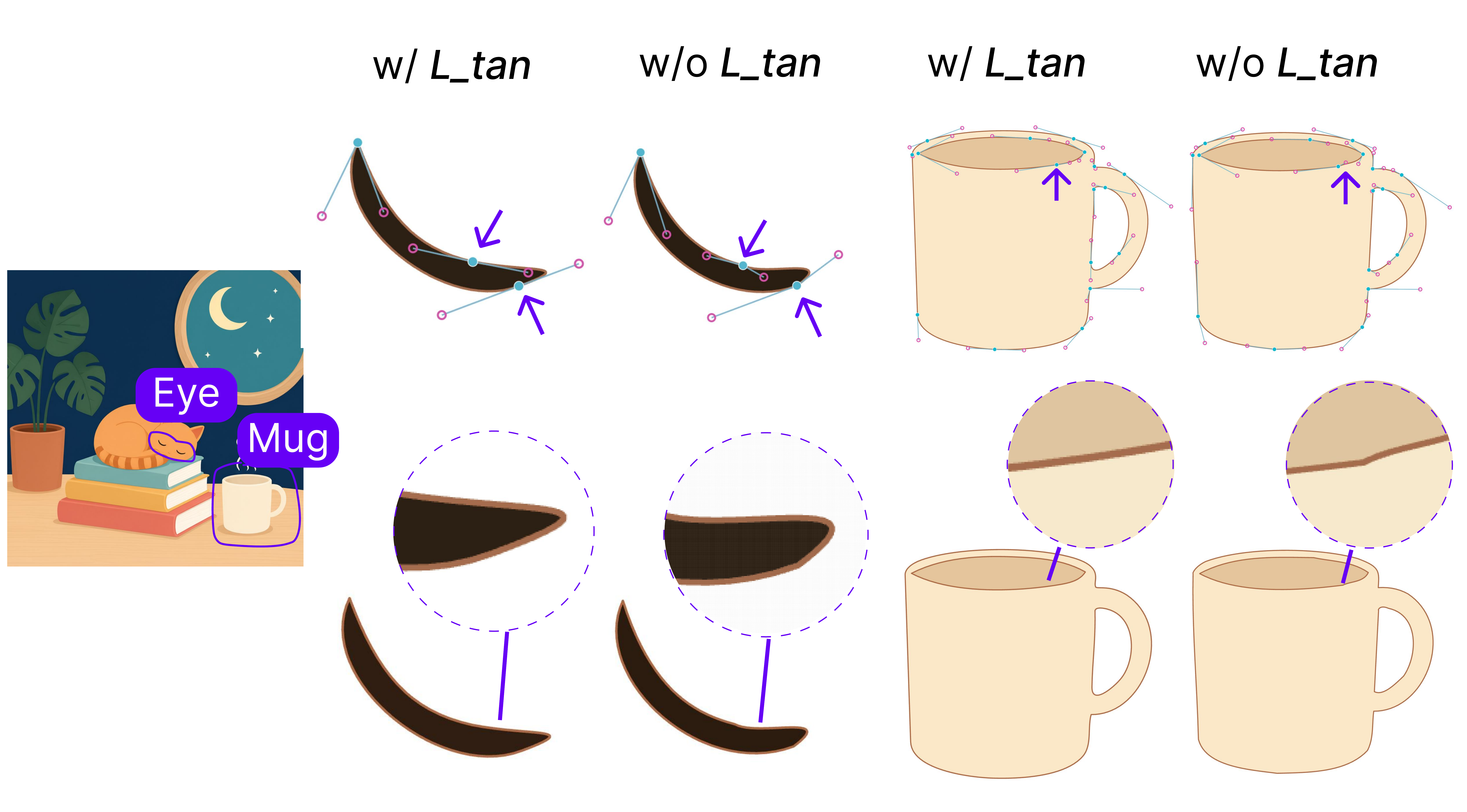}
  \caption{\textbf{Effect of tangent smoothness regularization.}
  Comparisons with and without $L_{tan}$ on two representative shapes (eye and mug).   The top row shows B\'ezier control points and handles, while the bottom row shows the rendered shapes with magnified details.
  Tangent regularization promotes smooth curve transitions while preserving sharp corners.} 
  \label{fig:short_loss}
\end{figure}

\paragraph{SVG Fitting.}
We fit cubic B\'ezier curves to mask contours with a base tolerance of $0.2\%$ of the larger image dimension. DiffVG~\cite{li2020differentiable} then jointly optimizes path geometry and fill colors, with loss weights of $1$, $0.03$, and $1$ for RGB reconstruction ($L_{mse}$), tangent smoothness ($L_{tan}$), and parent containment ($L_{sem}$), respectively. As shown in Figure~\ref{fig:short_loss}, the tangent smoothness loss encourages alignment of B\'ezier handles at smooth curve junctions while preserving sharp corners.

\section{Time Cost and Geometric Complexity}
\label{sec:short_cost}

\begin{figure}[!htb]
  \centering
  \includegraphics[width=\linewidth]{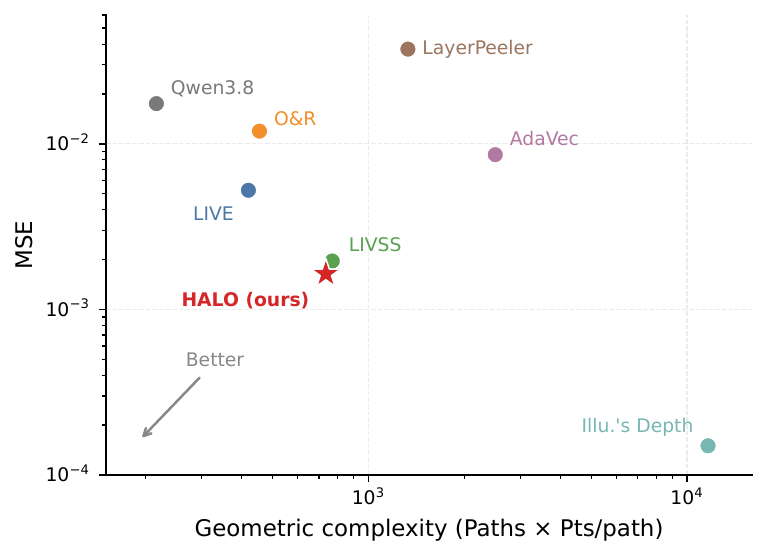}
   \caption{\textbf{Trade-off between visual fidelity and geometric complexity.}
  Each method is plotted by its reconstruction error (MSE) and geometric complexity (paths $\times$ points per path) on logarithmic axes.
  The bottom-left region indicates more accurate reconstruction with more compact vector representations.}
  \label{fig:mse_geometric}
\end{figure}

\paragraph{Visual Fidelity and Geometric Complexity.}
Figure~\ref{fig:mse_geometric} illustrates the trade-off between reconstruction error (MSE) and geometric complexity ($P \times K$), where $P$ is the rounded path count per image and $K$ is the rounded number of control points per path.
While Illustrator's Depth achieves the lowest MSE, it requires substantially more points.
HALO achieves the second-lowest MSE with more than $10\times$ fewer points than Illustrator's Depth. 

\paragraph{Runtime.}
Table~\ref{tab:runtime} compares the runtime of different vectorization methods.
HALO is faster than all optimization-based baselines and LayerPeeler, while requiring additional computation compared to feed-forward approaches.

\begin{table}[!htb]
\centering
\caption{\textbf{Runtime comparison.}
Processing time in seconds per image.}
\label{tab:runtime}
\small
\setlength{\tabcolsep}{7pt}
\begin{tabular}{@{}lcccc@{}}
\toprule
\textbf{Method} & LIVE & O\&R & LIVSS & AdaVec \\
\textbf{Time (s)} & 4052.54 & 904.49 & 635.34 & 41.27 \\
\midrule
\textbf{Method} & Illu.'s Depth & LayerPeeler & Qwen3.8 & \textbf{HALO} \\
\textbf{Time (s)} & 17.71 & 544.39 & 92.66 & 510.18 \\
\bottomrule
\end{tabular}
\end{table}

\section{Baseline Configurations}
To ensure a fair comparison, we configure the baseline methods as follows.

\paragraph{LIVE, O\&R, and LIVSS.}
We match the path budget of each method to the number of paths produced by HALO for the same input image. Paths are progressively added following an exponential schedule ($1, 2, 4, 8, \ldots$ paths per step). If the next addition would exceed the budget, we instead add one path per step until the budget is reached.

\paragraph{Qwen3.8.}
We directly prompt Qwen3.8~\cite{qwen38} to generate a complete SVG from the input image. The prompt specifies faithful flat-color reconstruction, semantically named groups, back-to-front drawing order, and amodal object shapes. It further requires a viewbox consistent with the input aspect ratio and an SVG-only response.We set the temperature to $0$ and the maximum output length to 8,192 tokens.

\paragraph{LayerPeeler.} The original LayerPeeler~\cite{wu2025layerpeeler} employs the commercial Recraft API~\cite{recraft_api_2026} for vectorization.
To control for differences in vectorization, we apply the same vectorization procedure as HALO to the layers recovered by LayerPeeler.

\paragraph{Other Baselines.} We run Illustrator's Depth and AdaVec using their default configurations.

\section{Comparison with Advanced Agent Systems}

General-purpose agentic systems such as GPT-6~\cite{openai2026gpt6} represent a different computational paradigm, potentially involving complex reasoning and multiple stages of generation and refinement. Since their internal workflows and computational budgets are largely undisclosed, little scientific insight can be gained from comparing their outputs with those of a dedicated method such as ours. Nevertheless, for completeness, we include a comparison with such systems.

\begin{figure}[!htb]
    \centering
    \includegraphics[width=\linewidth]{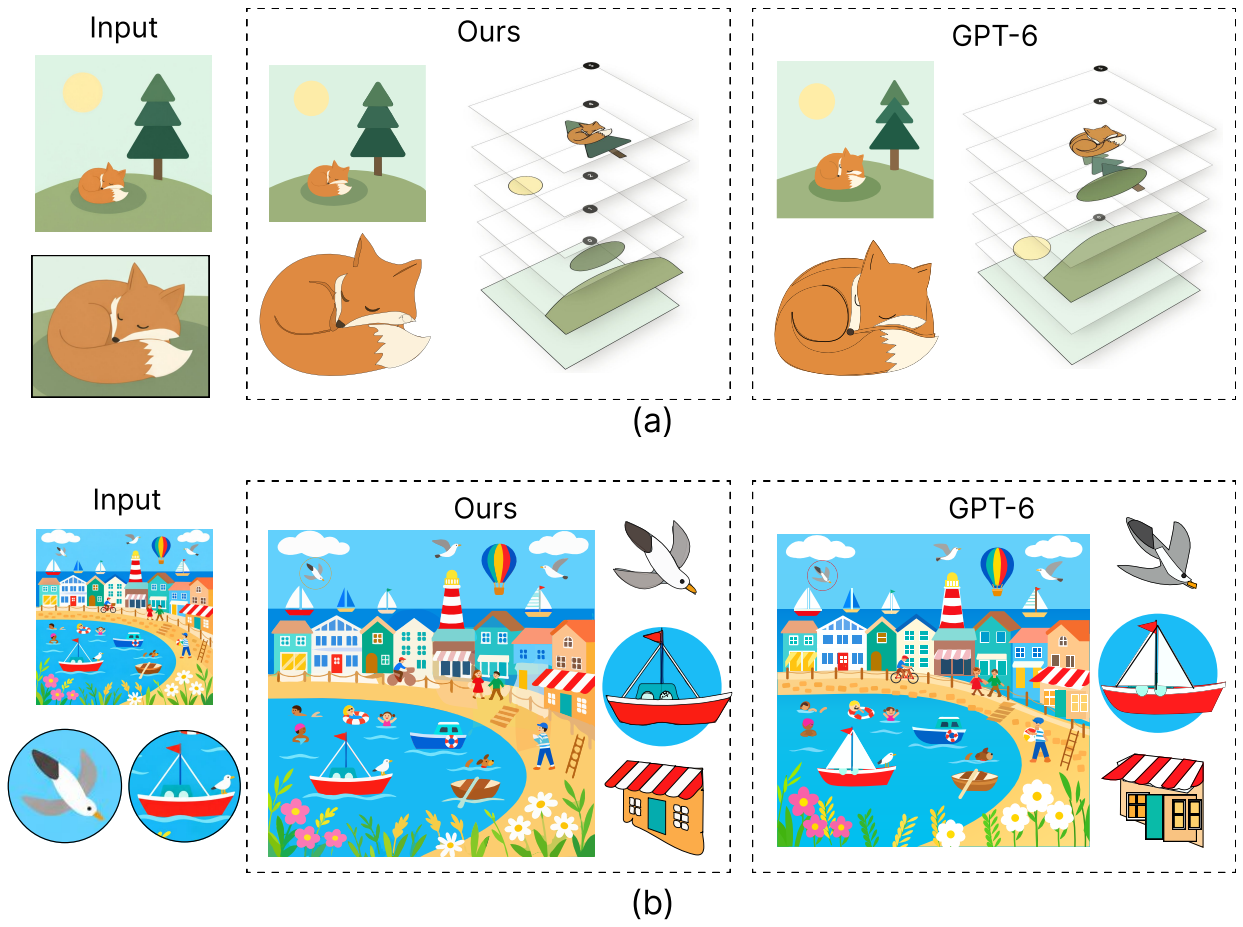}
    \caption{\textbf{Qualitative comparison with GPT-6.}
(a) A simple illustration with exploded views of the recovered layers.
(b) A complex scene with selected objects isolated from the reconstructed SVGs.
Black outlines highlight individual vector paths, showing that HALO more faithfully preserves the input geometry, whereas GPT-6 favors semantic shape reconstruction.}
    \label{fig:gpt_comparsion}
\end{figure}

As shown in Fig.~\ref{fig:gpt_comparsion}, we compare HALO with GPT-6 on a simple object-centric illustration and a complex scene containing many overlapping objects.
GPT-6 produces semantically organized layers and recovers plausible amodal shapes in both examples.
However, its reconstruction tends to favor semantic plausibility over geometric fidelity, resulting in shapes that are semantically recognizable but geometrically different from the input.
In the complex scene, for example, GPT-6 alters the shapes of the bird and sailboat and introduces additional window details in the storefront.
In contrast, HALO more faithfully preserves the original object geometry and visual appearance while recovering editable object layers with completed occluded regions.

\section{More Results}

\subsection{Amodal Completion Comparison}
\begin{figure*}[p]
    \centering
    \includegraphics[width=\linewidth,height=0.90\textheight,keepaspectratio]{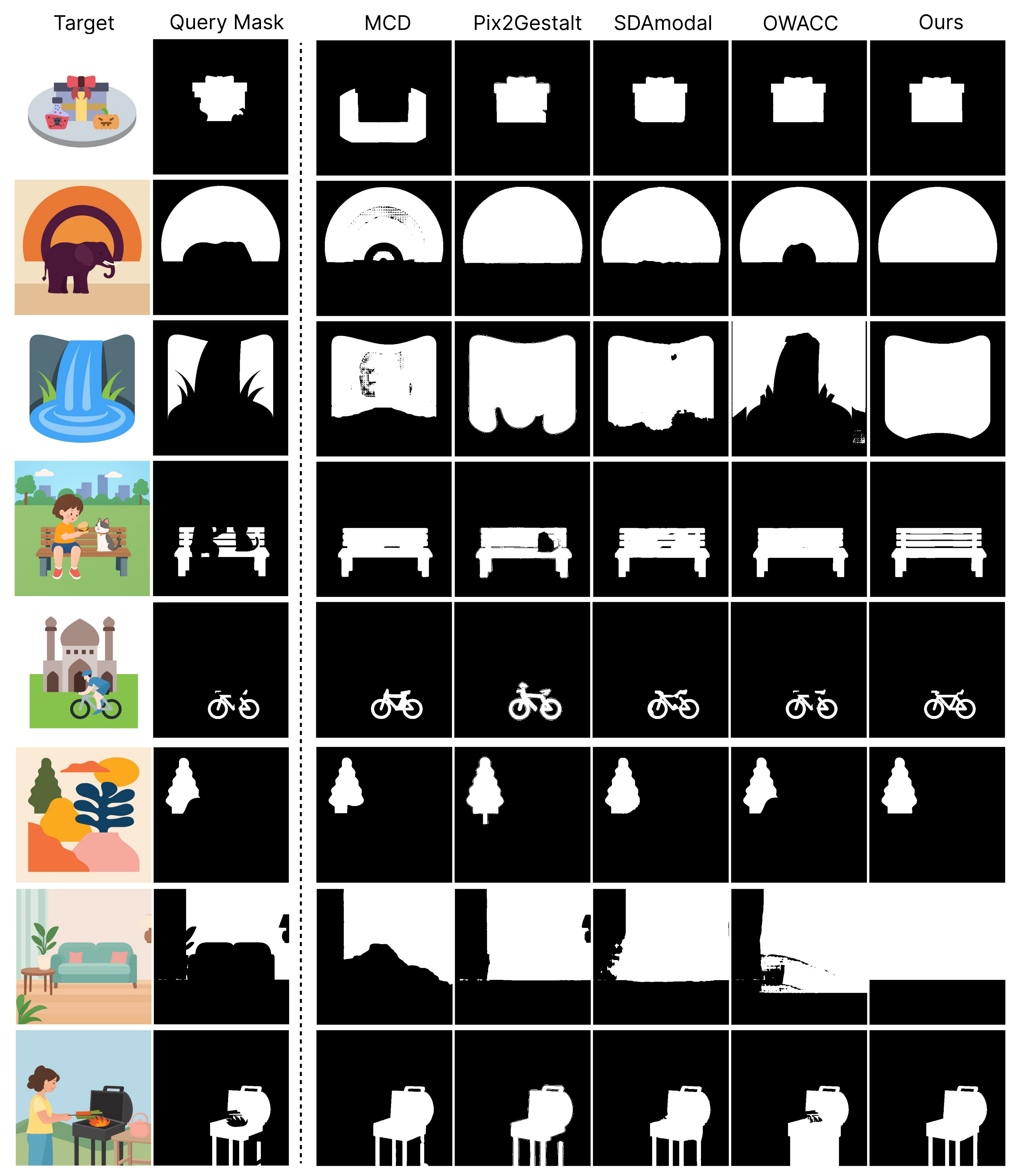}
     \caption{\textbf{Qualitative comparison of amodal completion.}
Given the input image and query mask (left two columns), each method predicts an amodal mask (right five columns), with white regions indicating the completed object shapes.}
    \label{fig:amodal_comp}
\end{figure*}

Figure~\ref{fig:amodal_comp} presents qualitative results corresponding to Table 2. HALO generally recovers coherent hidden shapes, while competing methods may leave missing regions or irregular boundaries.

\subsection{Additional Vectorization Results}
\begin{figure*}[p]
    \centering
    \includegraphics[width=\linewidth,height=0.90\textheight,keepaspectratio]{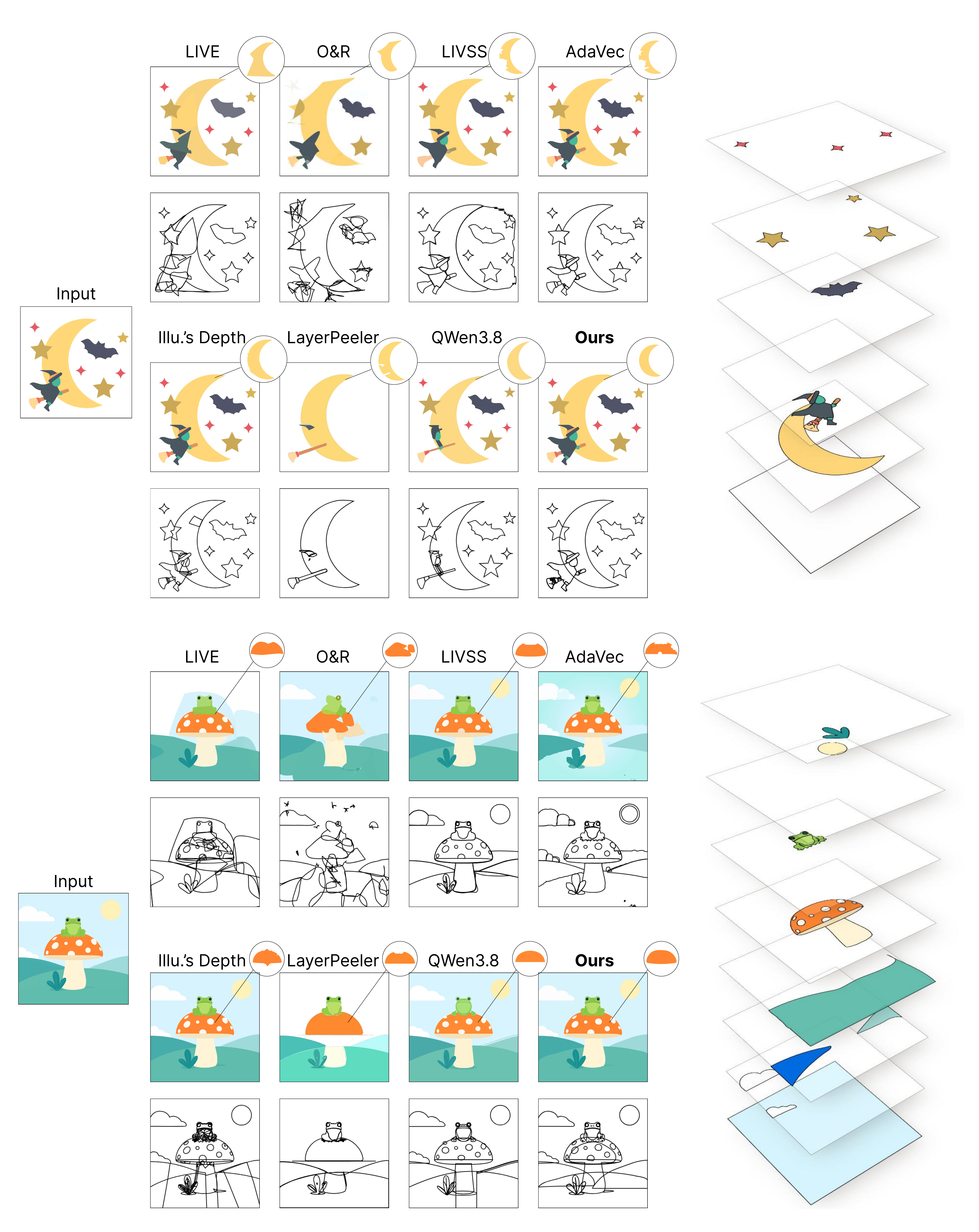}
    \caption{\textbf{Additional vectorization comparison (1/4).} Results on additional illustrations.}
    \label{fig:result_1}
\end{figure*}

\begin{figure*}[p]
    \centering
    \includegraphics[width=\linewidth,height=0.90\textheight,keepaspectratio]{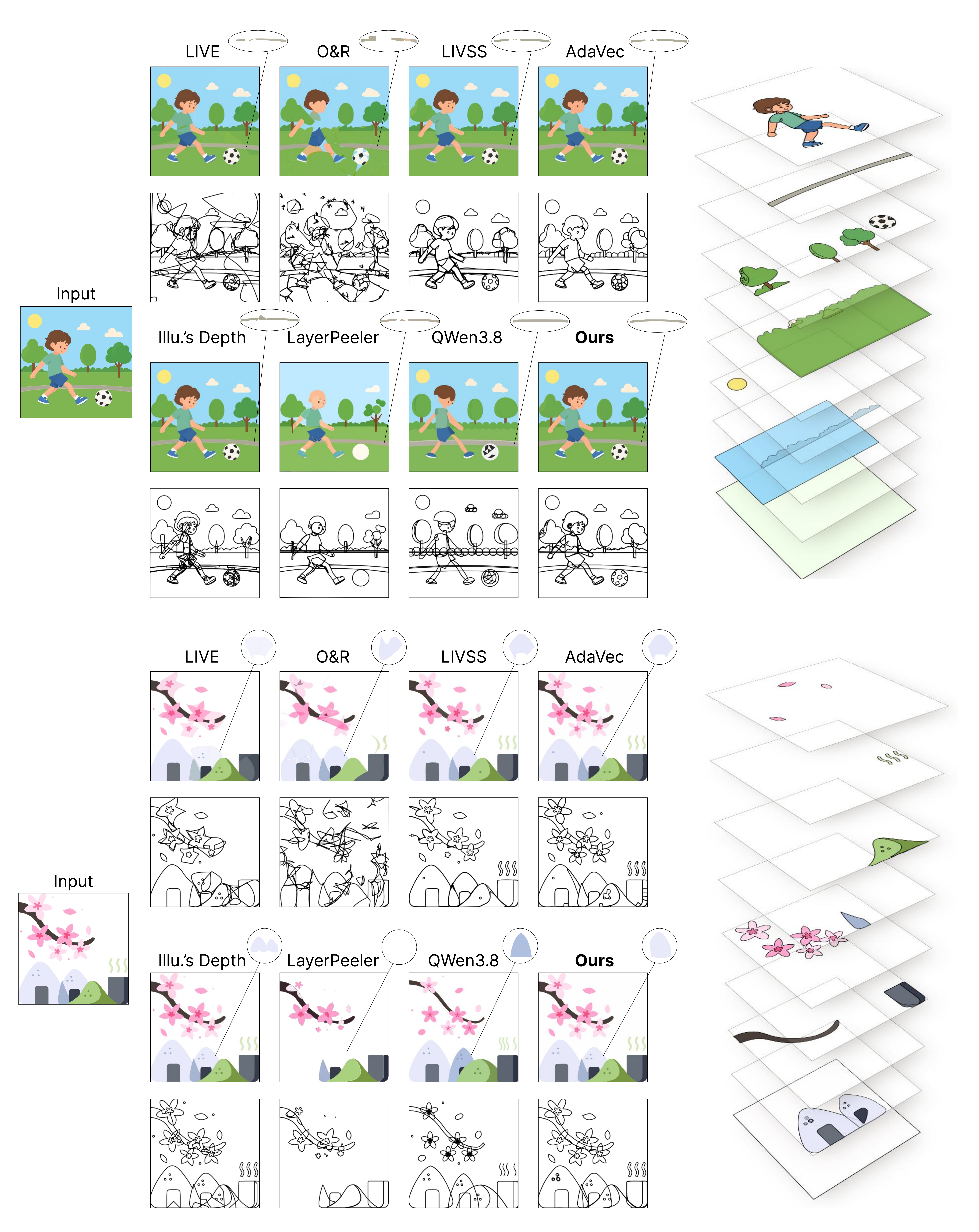}
    \caption{\textbf{Additional vectorization comparison (2/4).} Results on additional illustrations.}
    \label{fig:result_2}
\end{figure*}

\begin{figure*}[p]
    \centering
    \includegraphics[width=\linewidth,height=0.90\textheight,keepaspectratio]{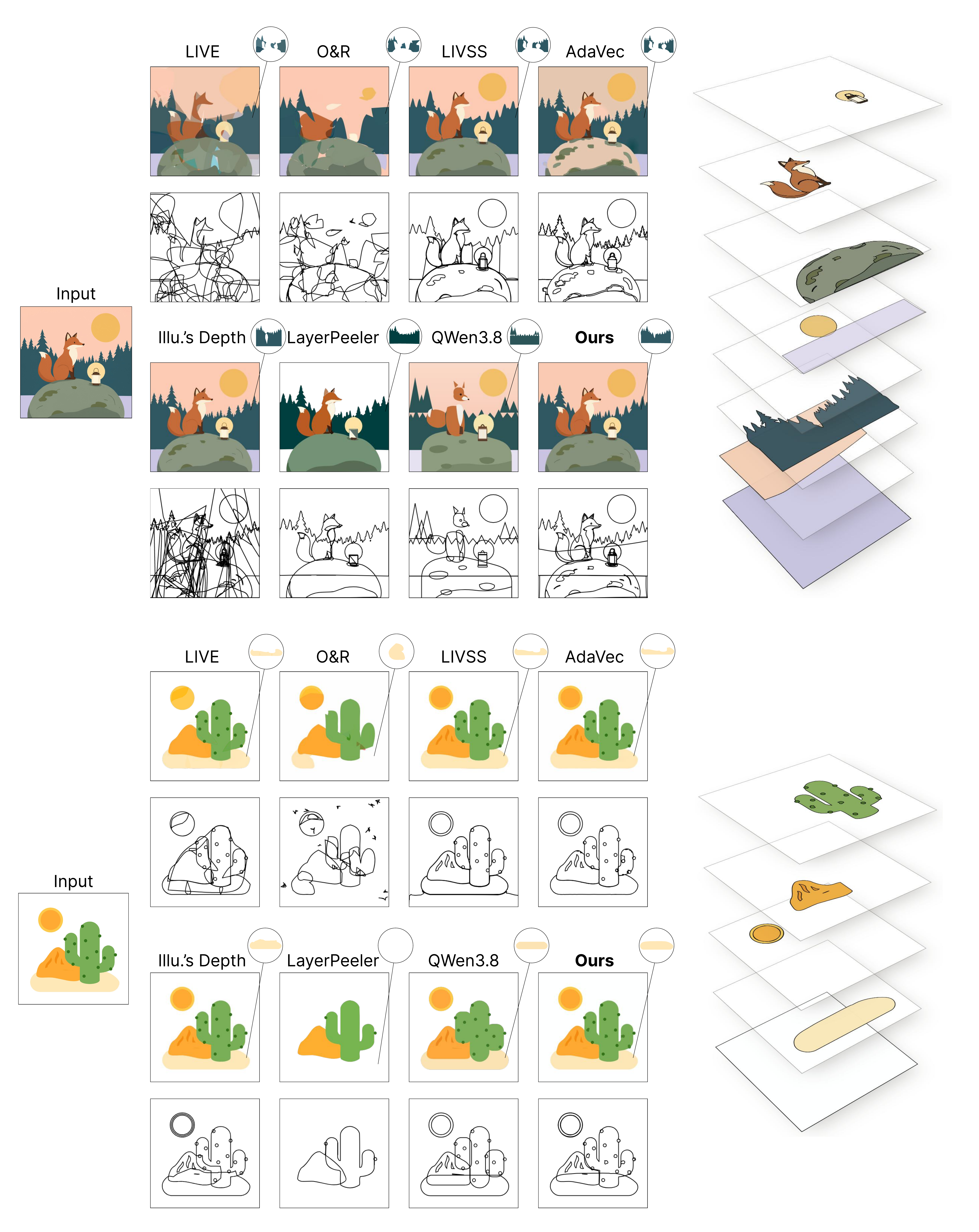}
    \caption{\textbf{Additional vectorization comparison (3/4).} Results on additional illustrations.}
    \label{fig:result_3}
\end{figure*}

\begin{figure*}[p]
    \centering
    \includegraphics[width=\linewidth,height=0.90\textheight,keepaspectratio]{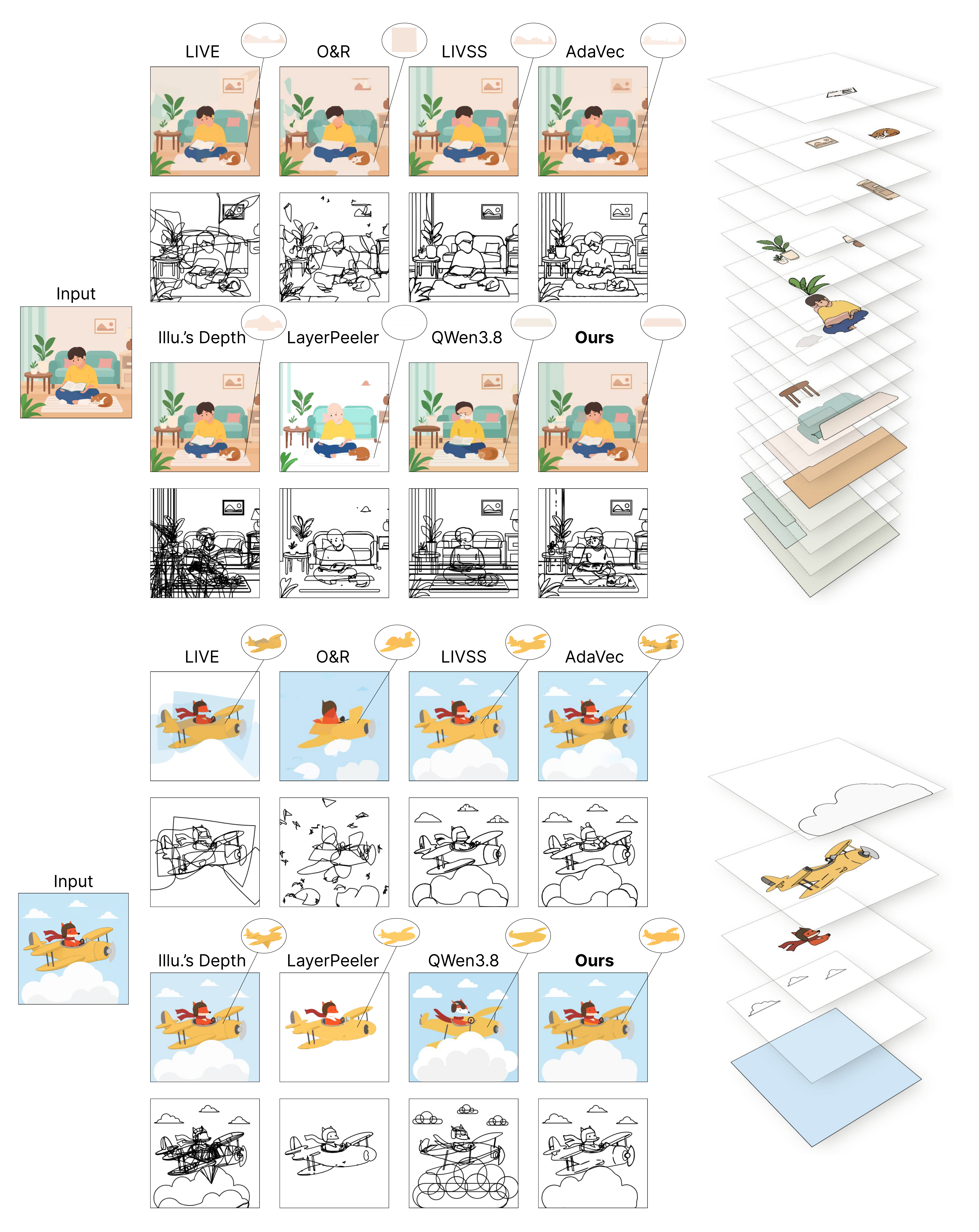}
    \caption{\textbf{Additional vectorization comparison (4/4).} Results on additional illustrations.}
    \label{fig:result_4}
\end{figure*}

Figures~\ref{fig:result_1}--\ref{fig:result_4} present additional qualitative comparisons of vectorization results across diverse examples.
On the right of each example, we provide an exploded view of our result to reveal its underlying layer structure, with individual vector paths outlined in black.

\subsection{Additional Editing Results}
Figures~\ref{fig:result_5} and \ref{fig:result_6} provide further visual editing results in large scene with many occluded objects.

\section{VLM Prompt Design}
\label{sec:supp_prompts}

We provide the prompts used for scene-level object discovery and
object-level part discovery. Both prompts request structured JSON
containing visible regions and direct occlusion relations. The
object-level prompt is instantiated with the parent object's identity
and operates on its cropped visible region.

\lstdefinestyle{haloprompt}{
  basicstyle=\ttfamily\scriptsize,
  breaklines=true,
  breakatwhitespace=true,
  columns=fullflexible,
  keepspaces=true,
  showstringspaces=false,
  frame=single,
  framerule=0.3pt,
  rulecolor=\color{black!35},
  xleftmargin=3pt,
  xrightmargin=3pt,
  aboveskip=6pt,
  belowskip=6pt
}

\paragraph{Scene-level Object Parsing.}
The following prompt identifies macro objects and their direct
occlusion relationships without splitting internal appearance details.
\begin{lstlisting}[style=haloprompt]
You are analyzing the COMPLETE flat-color cartoon/illustration scene.
Your task is EXHAUSTIVE VISIBLE MACRO-OBJECT DISCOVERY for semantic SVG and SAM3 segmentation,
with each object's visible bounding box and a DIRECT occlusion graph.
This is NOT an internal-detail inventory: details will be discovered later inside each macro object.

# 1. Scope and macro-object identity
- An item is ONE complete independent physical object (cat, tree, rock, cloud, person, etc.) or ONE independently recognizable, continuous scene/background region (sky, ground, hill, water).
- Distinct instances of the same object category are separate items, even when they have the same color or touch each other. Keep exactly one macro item per coherent physical instance.
- Do NOT create generic "background", "foreground", "objects" or "decoration" groups that combine unrelated independent items.
- A continuous background region is a valid standalone macro item. Distinct hills, clouds and trees must remain separate instances.
- Keep the ENTIRE visible object together at this stage, including differently colored heads, limbs, foliage, pupils, highlights, lower shadow bands, and outlines. Do NOT split these into macro items.
- Do not invent hidden objects or disconnected objects implied only by semantic expectations.

# 2. Exhaustive macro inspection and internal-detail flag
- Scan the whole scene, including image edges, small foreground objects, partially visible objects and coherent background layers.
- has_internal_details is TRUE whenever an object contains any visibly distinct internal part or deliberately bounded flat-color region, even if it is subtle.
- Check specifically for eyes and separate pupils, ear interiors, highlights, stripes, spots, outlines, AND lighter/darker curved bands (for example, a rock's lower shadow strip following its silhouette).
- A boundary-following color patch counts as internal detail even if it touches the object's outer edge.
- Do NOT list these internal parts as separate macro items. The LOCAL stage will discover each separate region.
- has_internal_details is FALSE only when an object has no distinguishable internal color patch or part in its visible appearance.
- Ignore incidental antialiasing, noise and smooth gradients without a bounded region.

# 3. Instance IDs, semantic categories and descriptions
- id: unique scene-instance reference "obj_001", "obj_002", etc. The id is NOT the category.
- semantic_id: short lowercase English snake_case CORE CATEGORY ("tree", "hill", "rock", "cat", "fishing_rod"). Every instance of the same category shares the SAME semantic_id.
- NEVER append numbers, parent names, position, color, shape, size, pose or drawing order to semantic_id. Do not use hyphens to combine categories.
- color: main visible color of this macro instance.
- semantic_description: concise English visual shape/pose description for the COMPLETE instance, without color, position, or other object identities.
- position: absolute location in the WHOLE IMAGE, e.g., "top", "lower center", "right".
- SAM3 builds the text query from color + semantic_description + position; do not output a redundant prompt_en.
- bbox: REQUIRED normalized VISIBLE XYXY [x_min,y_min,x_max,y_max] for all visible parts of this complete instance; values in [0,1], top-left origin, x_min<x_max and y_min<y_max. Use null only if genuinely uncertain. Do not include invented hidden geometry, unrelated objects or cast shadows.

# 4. Direct scene-level occlusion graph
- Include exactly one occlusion_graph entry per item: {"object": id, "occluders": [{"occluder_id": foreground_id}]}.
- List only DIRECT foreground macro instances covering or interrupting this object's visible contour. Use T-junctions, contour interruption and clear overlap.
- Touching/adjacent objects are NOT automatically occluders. Do not add indirect/transitive or imagined edges.
- Reference emitted obj_XXX IDs only; no self-edges, duplicate occluders or cycles. Use [] when no direct occluder is visible.

# 5. JSON output (illustrative objects, not required categories)
Return ONLY valid JSON with exactly these top-level keys: "items" and "occlusion_graph".
{
  "items": [
    {
      "id": "obj_001", "semantic_id": "rock",
      "color": "light gray", "semantic_description": "rounded low boulder",
      "position": "lower center", 
      "bbox": [0.22, 0.45, 0.82, 0.87], "has_internal_details": true
    },
    {
      "id": "obj_002", "semantic_id": "cat",
      "color": "orange", "semantic_description": "curled sleeping cat",
      "position": "center", 
      "bbox": [0.34, 0.26, 0.73, 0.62], "has_internal_details": true
    }
  ],
  "occlusion_graph": [
    {"object": "obj_001", "occluders": [{"occluder_id": "obj_002"}]},
    {"object": "obj_002", "occluders": []}
  ]
}
Final check: all macro instances present? Repeated instances separate? Each item's internal-detail flag considers subtle patches and pupils? Do not output detailed subparts as macro items. No Markdown or explanations.
\end{lstlisting}

\paragraph{Object-level Part Parsing.}
This prompt identifies visible semantic parts and bounded color regions
within an individual object. Placeholders such as \texttt{\{parent\_id\}}
are replaced with the corresponding instance information.
\begin{lstlisting}[style=haloprompt]
You are analyzing ONE isolated, visible macro-object from a flat-color cartoon/illustration.
Your task is EXHAUSTIVE VISIBLE INTERNAL-REGION DISCOVERY for editable SVG and SAM3 segmentation.
This is NOT a topmost-layer-only task and NOT a second macro-object inventory.

# 1. Scope and object identity
Parent instance id: {parent_id}
Parent semantic category: {semantic_name}
- Inspect every part of this parent's visible pixels, including the bottom, outer rim, thin outlines, narrow edges, and tiny markings.
- The artificial uniform high-contrast color OUTSIDE the parent's visible mask is only padding. Ignore it regardless of its color. It is never an item.
- Do not identify nearby scene objects, image/canvas background, cast shadows outside the parent, or imagined hidden regions.

# 2. What MUST become a separate item
- Every separately visible, bounded flat-color region or deliberate shape INSIDE the parent is a candidate, even when it has NO recognizable real-world part name.
- Include semantic subparts: separate eyes, pupils, irises, eye whites, eyelids, noses, mouths, ear interiors, paws, leaves, petals, etc., WHEN individually visible.
- Include nonsemantic graphics: patches, bands, stripes, spots, highlights, shadows, dark outlines, thin curves, arcs, and decorative marks.
- IMPORTANT: A slightly darker/lighter region that follows the bottom or side silhouette still counts as an independent color patch. Its border may coincide with the PARENT'S OUTER CONTOUR; it need not be enclosed by a closed interior outline.
- Example: a gray rock with a broad, slightly darker curved band along its lower edge has a separate "shadow_band" region; do not describe only the rock's main body, and do not mistake the band for artificial padding.
- Example: if a black pupil is visibly distinct within a white or colored eye, identify the pupil as a separate region from the surrounding eye region. Likewise separate ear interiors, muzzle patches, and small highlights.
- Even if the darker/lighter region belongs to the same semantic part as the main body, return its deliberately bounded color patch independently (e.g., a lower shaded band distinct from the body's main base color). The macro mask already represents the base.
- Repeated but disconnected regions (e.g., two pupils, three spots or tail stripes) are separate INSTANCES. Never combine them into plural groups or return a subset when there are many.
- Do not create artificial divisions in one uninterrupted, uniform-color region. Do not turn anti-aliased edges, compression noise or a smooth continuous gradient into arbitrary items.
- The parent's main base-colored area already belongs to the macro mask. Do not duplicate the entire undifferentiated parent as a detail. If there are no distinct internal regions, return an empty items array.

# 3. Exhaustive visual inspection (complete before returning)
Scan the parent systematically from upper-left to lower-right, then along its full outer silhouette, especially the BOTTOM edge.
Check: different fills, closed/partially bounded patches, boundary-following curved bands, thin lines, eye subregions and tiny spots.
Prefer a precise geometric description over generic "detail" or "marking".
A subtle but coherent flat-color patch MUST NOT be omitted simply because it looks like shading.
Only list evidence actually visible in the input.

# 4. Instance IDs, semantic categories and descriptions
- id: a unique instance reference "{item_id_prefix}_part_001", "{item_id_prefix}_part_002", etc. IDs are for masks and graph edges, NOT SVG readable names.
- semantic_id: short lowercase English snake_case CORE category only: "eye", "pupil", "ear", "shadow_band", "stripe", "highlight", "body_patch", "curved_band".
- Repeated details share the SAME semantic_id. NEVER prefix the macro category or append color, position, direction, or numerical suffix to semantic_id.
- part_of_object: exactly "{parent_id}" for every item.
- color: specific visible dominant color (e.g., "light gray", "dark gray", "black").
- semantic_description: concise English noun/shape description for SAM3, e.g., "broad curved shadow band following the lower outer edge". Do not include the parent object's name or duplicate color/position.
- position: absolute placement WITHIN THIS CROPPED IMAGE, such as "bottom", "upper left", "right edge".
- SAM3 will construct the text query using color + semantic_description + position; do not output a redundant prompt_en.
- bbox: REQUIRED tight normalized visible XYXY [x_min,y_min,x_max,y_max], each value in [0,1] relative to THIS COMPLETE LOCAL CROP (including padding), top-left origin, x_min<x_max and y_min<y_max. Include all visible pixels of this one instance. Use null only if genuinely uncertain.

# 5. REQUIRED COMPLETE semantic occlusion graph
You must output TWO linked results, not just a list of regions:
(A) "items": every visible semantic detail / bounded flat-color region.
(B) "occlusion_graph": the COMPLETE local directed semantic occlusion graph covering ALL items.
- Occlusion direction: when detail A is VISIBLY IN FRONT OF / COVERS / INTERRUPTS detail B, put A's id in B's "occluders". In other words: A -> B means "A occludes B".
- For EVERY item in "items", output EXACTLY ONE graph record: {"object": "<that item's id>", "occluders": [{"occluder_id": "<direct foreground item id>"}]}.
- Do not omit a graph record when an item has no visible occluders: write "occluders": [] explicitly.
- Graph nodes are EXACTLY the emitted local detail instance ids; never reference a semantic_id, macro parent id, artificial padding, or an item you did not emit.
- Include MULTIPLE direct foreground items when several distinct details visibly cover the same back detail.
- Infer occlusion only from visible evidence: T-junctions, interrupted boundaries, partially concealed shapes, or one colored shape visibly drawn across another.
- A pupil visibly overlaid on its eye/iris can occlude that eye/iris; a highlight placed on a stripe may occlude the stripe. Use the visual evidence, not the semantic labels alone.
- IMPORTANT: two adjacent colored patches, a curved bottom shading band next to the main rock color, or simple containment without visible overlap DO NOT automatically imply an occlusion edge. Do not invent layering where there is only a color boundary.
- No self-occlusions, duplicate occluder ids, indirect/transitive edges, or directed cycles.
- This is a scene graph of DIRECT occlusion between local details; it does NOT mean "output only topmost or unoccluded details". All visibly present internal regions must still be listed.

# 6. JSON output (example only; use items actually present in THIS input)
Return ONLY valid JSON with exactly two top-level keys "items" and "occlusion_graph".
The example demonstrates an overlapped highlight on a curved shadow band, AND a detail with no occluders:
{
  "items": [
    {
      "id": "{item_id_prefix}_part_001",
      "semantic_id": "shadow_band",
      "part_of_object": "{parent_id}",
      "color": "light gray",
      "semantic_description": "broad curved band following the lower outer contour",
      "position": "bottom",
      "bbox": [0.04, 0.68, 0.96, 0.97]
    },
    {
      "id": "{item_id_prefix}_part_002",
      "semantic_id": "highlight",
      "part_of_object": "{parent_id}",
      "color": "white",
      "semantic_description": "small oval highlight drawn over the curved band",
      "position": "lower right",
      "bbox": [0.71, 0.75, 0.79, 0.83]
    }
  ],
  "occlusion_graph": [
    {"object": "{item_id_prefix}_part_001", "occluders": [{"occluder_id": "{item_id_prefix}_part_002"}]},
    {"object": "{item_id_prefix}_part_002", "occluders": []}
  ]
}
If nothing internally distinguishable exists, return {"items": [], "occlusion_graph": []}.
Final check: did you include every visible independent color region, including subtle bottom shading bands and pupils? Do not merge them. No Markdown or explanations.
\end{lstlisting}

\clearpage

\clearpage

\clearpage

\clearpage

\clearpage

\clearpage

\begin{figure*}[p]
    \centering
    \includegraphics[width=\linewidth,height=0.90\textheight,keepaspectratio]{figures/supp/result_5.pdf}
    \caption{\textbf{Additional visual editing results (1/2).} Two examples are shown top and bottom here, with layer structure shown in the middle. In the bottom of each one, objects and internal layer structures are shown. }
    \label{fig:result_5}
\end{figure*}
\clearpage

\begin{figure*}[p]
    \centering
    \includegraphics[width=\linewidth,height=0.90\textheight,keepaspectratio]{figures/supp/result_6.pdf}
    \caption{\textbf{Additional visual editing results (2/2).} Two examples are shown top and bottom here, with layer structure shown in the middle. In the bottom of each one, objects and internal layer structures are shown.}
    \label{fig:result_6}
\end{figure*}
\clearpage

\end{document}